\documentclass{IEEEoj}
\usepackage{amsmath,amsfonts}
\usepackage{algorithmic}
\usepackage{algorithm}
\usepackage{array}
\usepackage[caption=false,font=normalsize,labelfont=sf,textfont=sf]{subfig}
\usepackage{textcomp}
\usepackage{stfloats}
\usepackage{url}
\usepackage{verbatim}
\usepackage{graphicx}
\usepackage{cite}

\DeclareMathAlphabet{\mathpzc}{OT1}{pzc}{m}{it}

\usepackage{graphics} 
\usepackage{multirow}
\usepackage{subcaption} 
\usepackage{epsfig} 
\usepackage{amsmath} 
\usepackage{amssymb}  
\usepackage{mathrsfs}  
\usepackage{mathrsfs}
\usepackage[table]{xcolor}

\def\BibTeX{{\rm B\kern-.05em{\sc i\kern-.025em b}\kern-.08em
    T\kern-.1667em\lower.7ex\hbox{E}\kern-.125emX}}
\AtBeginDocument{\definecolor{ojcolor}{cmyk}{0.93,0.59,0.15,0.02}}
\def\OJlogo{\vspace{-14pt}\includegraphics[height=28pt]{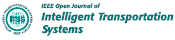}}

\AddToHook{shipout/foreground}{%
  \put(\dimexpr\paperwidth-17.5cm\relax,-0.5\paperheight){%
    \makebox(0,0){\rotatebox{90}{\normalsize\color{gray}%
      Published in IEEE Open Journal of Intelligent Transportation Systems (2026), DOI: 10.1109/OJITS.2026.3724963. }}}}

\begin{document}

\receiveddate{XX Month, XXXX}
\reviseddate{XX Month, XXXX}
\accepteddate{XX Month, XXXX}
\publisheddate{XX Month, XXXX}
\currentdate{XX Month, XXXX}
\doiinfo{OJITS.XXXX.XXXX}

\title{Evidential- and Particle-based Drivable Dynamic Occupancy Grid}

\author{VÍCTOR JIMÉNEZ-BERMEJO\authorrefmark{1}, JUAN LUIS HORTELANO\authorrefmark{1}, JORGE GODOY\authorrefmark{1}, AND JORGE VILLAGRA\authorrefmark{1}}
\affil{The authors are with Centre for Automation and Robotics(CAR), CSIC, ctra. de Campo Real Km 0.200, 28500 Arganda del Rey, Madrid, Spain.}

\corresp{CORRESPONDING AUTHOR: Víctor Jiménez-Bermejo (e-mail: victor.jimenez@csic.es).}
\authornote{This work was supported in part by Ministerio de Ciencia e Innovación (MCIN)/Agencia Estatal de Investigación (AEI)/10.13039/501100011033 with the Projects TRUEMAP and HAL4SDV under Grant PID2024-162517OB-I00 and Grant PCI2024-153481; and in part by the European Commission and Key Digital Technologies (KTD) Joint Undertaking through the Project HAL4SDV under Grant 101139789.} 
\markboth{Preparation of Papers for IEEE OPEN JOURNALS}{Author \textit{et al.}}

\begin{abstract}
Comprehensive modeling of the surrounding environment is essential for autonomous vehicles. Occupancy Grids are widely used for this purpose due to their ability to represent any type of obstacles, as well as free and unknown space. 
However, in addition to the occupancy state, additional features are required to effectively describe driving scenarios, including obstacle dynamics, obstacle classification, and drivable space. 
This work proposes a novel Drivable Dynamic Occupancy Grid that jointly estimates these four features. 
This objective is accomplished through a temporal filtering that employs an evidential representation to jointly model occupancy and semantic data, in combination with a particle filter for estimating dynamic states.
The obtained unified representation ensures a consistent and homogeneous scene description, while also enabling the harnessing of synergies between the estimated features to enhance overall estimation. 
Experimental results using real sensor data from urban scenarios demonstrate the effectiveness of the proposed method and show improvements over previous work.

\end{abstract}


\maketitle

\section{Introduction}
\label{sec:introduction}

\IEEEPARstart{I}{n} autonomous driving, perception of the environment is a fundamental task, as it enables the vehicle to interpret the current state of its surroundings. 
In the domains of obstacle detection and navigable space estimation, Occupancy Grids (OGs) have become a popular approach, as they allow for modeling any type of obstacle and delimiting the free and unknown areas. 
However, driving scenarios are inherently complex and cannot be adequately described by an occupancy-based representation alone. For instance, to interact with obstacles adequately, the knowledge of their motion is required; while for an area to be navigable by vehicles, it must not only be free of obstacles but also drivable.

As a result, numerous extensions have been proposed, receiving special attention the estimation of the dynamic state---Dynamic Occupancy \mbox{Grids (DOG)~\cite{2003_Coue, 2011_Danescu, 2018_Nuss, 2018_Steyer_grid, 2015_Rummelhard}---and} the inclusion of semantic information---Semantic Occupancy Grids (SOG)~\cite{2015_Kurdej, 2023_Zhang, 2021_Richter, 2019_Thomas, 2019_Lu, 2020_Roddick}.  
Moreover, several works have explored the combination of both approaches to obtain a more comprehensive description of the environment and improve overall performance by exploiting their synergies. 
Nevertheless, this is often done focusing only on enriching the obstacle description \cite{2018_Steyer_grid, 2014_Negre, 2015_Rummelhard, 2024_Jang, 2023_Victor_framework, 2022_Schreiber, 2019_Erkent, 2023_Huet, 2020_Vatavu}, 
with few works addressing the joint modeling of obstacles' dynamics and drivable space 
\cite{JL_LOGICplus, 2022_Schreiber, 2019_Erkent, 2019_Thomas, 2023_Victor_framework}. 
Furthermore, among those providing such a combined description, most rely on neural networks, thus depending on training data availability. Many also decouple the obstacles from the drivable space modeling by maintaining two \mbox{frameworks---and} potentially leading to inconsistencies---or do not include a temporal filtering step.

In this context, the present work proposes a Drivable Dynamic Occupancy Grid (DDOG) capable of jointly modeling the dynamic state of obstacles and semantic information about both obstacles and drivable space. It also performs temporal filtering to enhance robustness and ensure consistency over time, while functioning independently of learning-based methods.

It is built upon our previous work \cite{JL_LOGICplus}, which employs an evidential grid to model occupancy and drivability states together, and a particle filter to estimate obstacles' dynamic state. 
Although this approach successfully addresses three of the targeted tasks (occupancy, dynamic state and drivability semantics), it lacks a classification of the occupied space, thereby missing the opportunity to exploit semantic-based synergies that can improve the estimation of the dynamic state. Additionally, the drivable space estimation is entirely dependent on free space evidence, which rapidly decreases in real-world driving scenarios, leading to a progressive loss of drivability information. Lastly, the filtering process requires improvement: it does not yet leverage the evidential multi-hypothesis framework or the semantic interpretation of hypotheses, both of which are essential for achieving robust and temporally consistent results.

This work focuses on addressing the aforementioned limitations. 
Firstly, to obtain the desired semantic description, the classic occupancy-based environment representation is extended by refining the occupied space into occupied-dynamic or occupied-static, and free space into free-drivable or free-non-drivable. 
The resultant frame of discernment (FoD), not only enables a robust filtering of moving obstacles and navigable (free and drivable) \mbox{space---both} critical tasks in autonomous \mbox{driving---but} also the derivation of additional meaningful hypotheses, such as the concept of \textit{passable drivable area}: space either free and drivable or occupied by a dynamic obstacle. 

Then, this new set of hypotheses and their semantic meaning are leveraged to improve the DDOG performance. The dynamic--static division is closely related to dynamic state estimation and can therefore be used to improve it (particularly by mitigating false positives, which is a common issue in particle-based DOGs \cite{2018_Steyer_grid, 2023_Victor_framework}). Moreover, the concept of \textit{passable area} enhances the navigable space estimation by enabling a more accurate modeling of free space volatility, capturing both temporal uncertainty and the persistence of the drivability state.

Lastly, to integrate these new capabilities, the DDOG algorithm from \cite{JL_LOGICplus} is reformulated. First, the temporal filtering mechanism of the grid is redesigned to accommodate the new hypotheses and to take advantage of their semantic interpretation for better conflict handling. Second, the estimation of the dynamic state is limited to occupied and occupied-dynamic hypotheses, reducing particle usage in static regions and eliminating the need for convergence in occupied-dynamic classification. These modifications ensure that the framework remains functional even in the absence of semantic input, reverting to a standard DOG in such a case.

To summarize, the main contributions of this article are:
\begin{itemize}
    \item A novel Drivable Dynamic Occupancy Grid approach that is able to jointly model the environment by integrating occupancy, obstacle and drivable space semantics, as well as obstacles' dynamic state.

    \item An evidential framework design that leverages the multi-hypotheses capability and the semantic interpretation of data to obtain a more comprehensive description and improve overall performance.
\end{itemize}

The paper is structured as follows: Section \ref{sec:related_work} reviews the related work in the literature. Section~\ref{sec:overview} presents an overview of the proposed approach. Sections~\ref{sec:representation} and \ref{sec:filtering} detail the proposed DDOG environment representation and temporal filtering process, respectively; followed by Section~\ref{sec:LiDAR_observed_grid}, which explains how to calculate semantic input data using only LiDAR sensors. Section~\ref{sec:results} analyzes the performance of the proposed approach both qualitatively and quantitatively. Finally, Section~\ref{sec:conclusions} provides the concluding remarks and discusses future work.

\section{Related Works}
\label{sec:related_work}

As previously introduced, OGs \cite{elfes_1989} are widely used for environment estimation due to their various advantages. However, to better model the complexity of driving scenarios, several extensions have been proposed, including the integration of semantic data \cite{2015_Kurdej, 2023_Zhang}, dynamic states \cite{2018_Steyer_grid, 2018_Nuss}, \mbox{object-level} representations \cite{2023_Victor_framework, 2020_Steyer} and risk assessment \cite{2016_Rummelhard}, among others. 
This work focuses on approaches for semantic and dynamic state estimation. 

The current section presents a brief review of approaches for semantic and dynamic state modeling individually, followed by works that tackle both tasks simultaneously.

\subsection{Semantic Occupancy Grid}

Semantic information plays an important role in driving scenarios, as they are comprised of multiple types of obstacles, which vary in behavior and relevance, and the areas where vehicles can circulate are strictly delimited. 
For this reason, several approaches propose SOGs that include labels such as \textit{movable, static, car, pedestrian, drivable, road, sidewalk, etc.} 

This occupancy--semantic extension can be achieved through different strategies, namely statistical probabilistic models \cite{2023_Zhang, 2020_Roddick}, evidential approaches \cite{2015_Kurdej, 2021_Richter, 2019_Thomas, 2020_Li} and data-driven learning methods \cite{2019_Erkent, 2019_Lu, 2020_Roddick}. 
The evidential approach receives particular interest as it presents several advantages: facilitates the representation of several classes and their combinations, handles uncertainty, and allows for distinguishing between missing and conflicting information.
Numerous works illustrate this. For instance, the authors in \cite{2021_Richter} integrate semantic data from images by refining the occupied space into \textit{car, pedestrian, non-movable, etc.} and the free space into \textit{street, sidewalk} and \textit{terrain}. \cite{2015_Kurdej} uses a similar frame of discernment, but derives the semantic information by analyzing LiDAR data measurements over-time and from prior knowledge maps; as a result, occupied space may belong to different hypotheses (\textit{movable, unmapped infrastructure, etc.}) and progressively converge to one of them.

\subsection{Dynamic Occupancy Grid}

Modeling the dynamic state of obstacles is also essential for accurately describing driving scenarios, particularly since the ego-vehicle primarily interacts with moving obstacles.
Therefore, different strategies to achieve this objective can be found in the literature, such as transition models \cite{2003_Coue, 2009_Gindele, 2025_Gaspar}, \mbox{object-level} corrections \cite{2012_Schueler, 2010_Bouzouraa} or neural networks \cite{2021_Schreiber}. 
However, most well-established ones rely on particle-based methods \cite{2011_Danescu, 2018_Nuss, 2018_Steyer_grid, 2015_Rummelhard}, as they offer good performance, do not depend on training data, and are consistent with the object-agnostic nature of OGs---that is, they do not depend on specific object types or instance associations. 

In general terms, these works integrate a particle filter along with the occupancy grid and bound the particles' existence to the occupancy state---e.g., the weight of particles within a cell is proportional to the occupancy value. Particles are characterized by position and velocity, and are predicted, weighted, and resampled, thereby yielding a robust filtering of the velocity distribution of each cell. 
Interesting reviews of these works can be found in \cite{2015_Yuan, 2017_Salvo}.

\subsection{Semantic Dynamic Occupancy Grid}

Given the potential of both extensions, some proposals integrate them into a unified framework. This not only provides a more comprehensive description but also leverages the synergies between them.

This combination is usually found in works that complement the dynamic state estimation with semantic information about the obstacles. 
\cite{2015_Rummelhard} and \cite{2018_Steyer_grid} present, respectively, probabilistic and evidential approaches that consider occupied-dynamic and occupied-static. This division enables the use of particles to model dynamic cells, while static cells are assumed to have zero velocity. 
\cite{2024_Jang} and \cite{2023_Victor_framework} extend the particle-based DOG of \cite{2018_Nuss} with an additional semantic layer that addresses obstacle types and also uses the semantic condition to influence the dynamic state estimation. 
\cite{2020_Vatavu} utilizes several particle filters which share higher-level object data, including a semantic label. 
Among learning-based approaches, \cite{2019_Erkent} fuses the DOG of \cite{2015_Rummelhard} with semantically segmented images, and \cite{2022_Schreiber} uses a recurrent neural network to compute a Semantic Dynamic Occupancy Grid.

Comparatively, fewer works include semantic information concerning the navigability. 
\cite{2018_Steyer_grid} exploits the evidential representation and the dynamic--static division to derive the concept of \textit{passable area}: space previously modeled as free but currently unmeasured, and thus either still free or temporarily occupied by a dynamic obstacle. 
This set of hypotheses allows for better distinction between the temporary and permanent environment, as demonstrated by \cite{2023_Huet}, who uses it to generate a background map.
Nonetheless, despite this new utility, the passable area only accounts for the potential absence of obstacles, without distinguishing the space where vehicles are permitted to drive.

From the previously mentioned works, \cite{2022_Schreiber} and \cite{2019_Erkent} also include classifications of drivable areas or more specific terrain labels, such as \textit{road} or \textit{sidewalk}. Nevertheless, these works are subject to training availability. 
\cite{2019_Thomas} mentions the use of the DOG of \cite{2018_Steyer_grid} and the object-level tracking of \cite{2017_steyer_tracking} as input for their road-centered SOG. However, this requires maintaining two separate OG-based frameworks, which may lead to misalignments.
\cite{2023_Victor_framework} introduces a new layer to mark road cells and uses it to classify occupied space by obstacle type. Nonetheless, this information is obtained from a prior knowledge map, which is assumed as an ideal input, without accounting for uncertainty or performing a filtering over-time.

In a previous work, we extended the evidential- and particle-based DOG of \cite{2018_Nuss} by refining the free space into drivable and non-drivable---classification obtained using only LiDAR data and non-learning-based techniques. 
However, this approach overlooks occupied space semantics, and the drivability information is lost over time due to its dependence on free space. Moreover, partly due to the limited semantics, the filtering step is directly solved using Dempster's combination rule, without leveraging the hypotheses' semantic meaning. 

The current work builds upon this approach, addressing the mentioned limitations and redesigning the filtering process to leverage the synergies between semantic and dynamic estimation. 
Furthermore, although other sources of semantic information can be used, new semantic obstacle information is still derived using only LiDAR data and without relying on learning-based methods.

\section{Approach Overview}
\label{sec:overview}

The proposed approach describes the environment in terms of (i)~occupancy, (ii)~obstacle dynamic semantics, (iii)~drivability semantics, and (iv)~obstacles' dynamic states. To achieve this description, a combination of an evidential grid and a particle filter is used. 

The evidential grid is in charge of the occupancy--semantic environment description. A frame of discernment that refines the occupied space into occupied-dynamic and occupied-static, and the free space into free-drivable and free-non-drivable, is proposed. Also, certain supersets with useful semantic meaning are considered, such as occupied space with unknown dynamic classification or passable space---see Section~\ref{sec:grid_representation}.

The particle filter is used to model the dynamic state of moving obstacles. With this aim, particles with a 2D position and velocity vector are distributed across cells that are occupied and potentially associated with dynamic objects. Particles can move freely across grid cells, but their weight depends on the occupied and occupied-dynamic occupancy evidence of the cell they occupy--see Section~\ref{sec:dyn_state_and_particle_filter} for further details.

The framework follows an \mbox{observation--prediction--update} process (Section~\ref{sec:filtering}). The environment observation is performed only at cell-level in terms of occupancy and semantics. In contrast, the prediction and update steps are carried out jointly for both the evidential grid and the particles, taking advantage of their intrinsic connection.

\begin{figure}[!h]
    \centering
    \includegraphics[width=0.98\columnwidth]{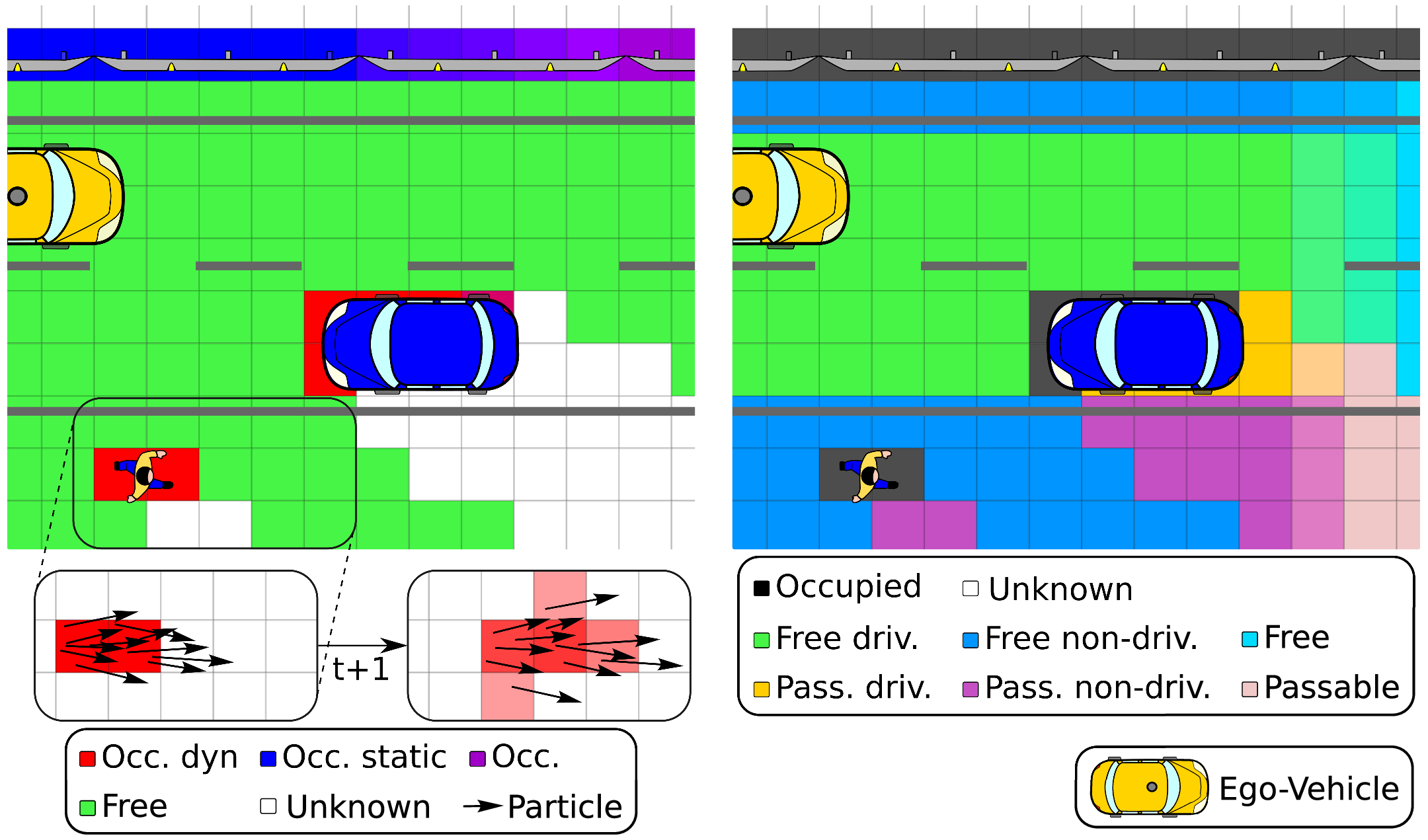}
    \caption{Drivable Dynamic Occupancy Grid overview. Left: Representation focused on dynamic semantics and particle distribution. Right: Representation focused on drivability semantics. }
    \label{fig:ejemplo_DDOG_intro}
\end{figure}

Fig.~\ref{fig:ejemplo_DDOG_intro} provides an illustrative example of the proposed DDOG. For ease of representation and interpretation, it is shown twice: first highlighting the obstacle dynamic semantics and the particles, and then highlighting the drivability semantics. Cells' colors reflect the combined values of their hypotheses, computed as a weighted average.

\begin{figure}[!h]
    \centering
    \includegraphics[width=\columnwidth]{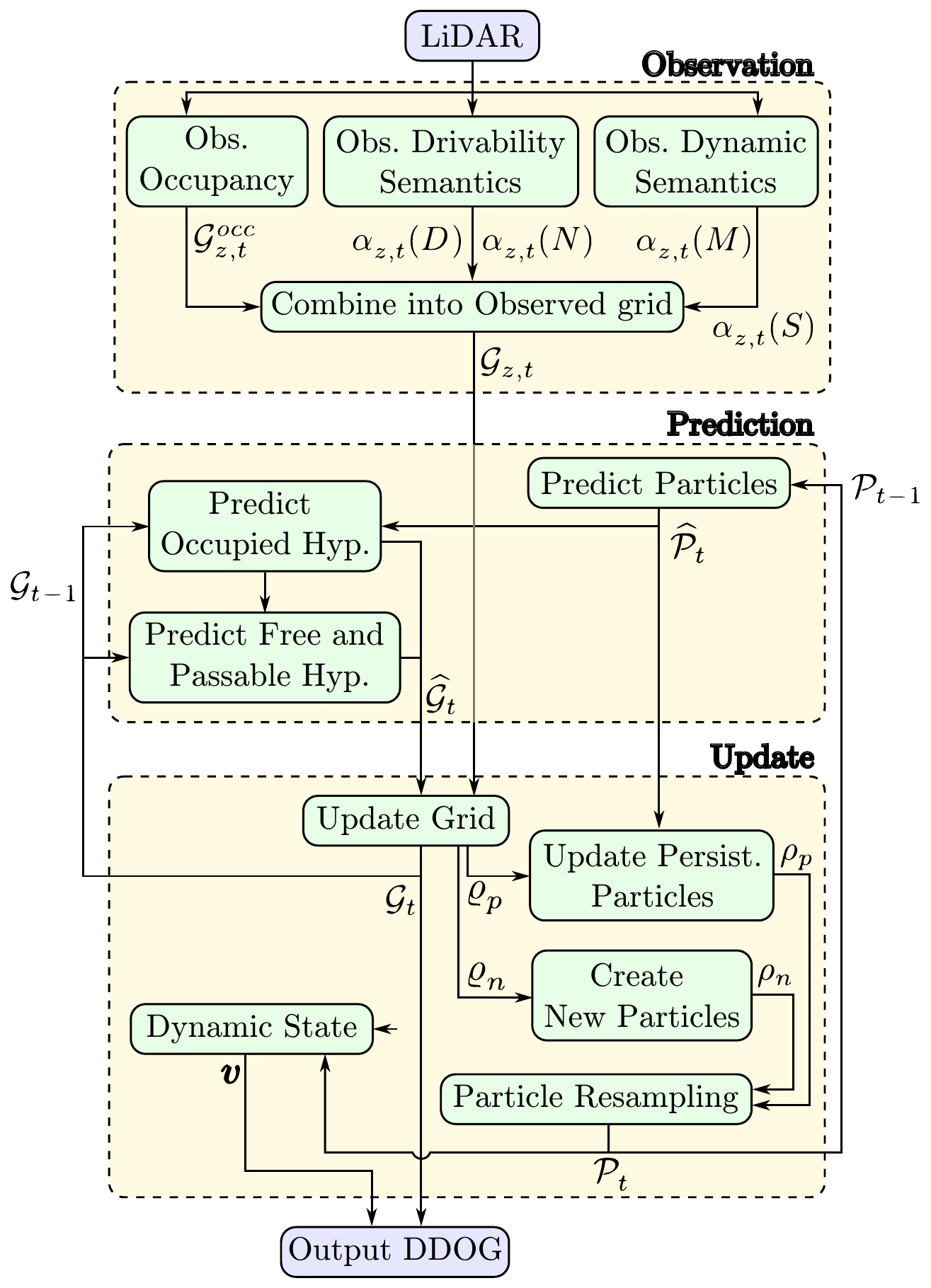}
    \caption{
Diagram of the main steps of the DDOG algorithm.}
    \label{fig:esquema}
\end{figure}

To facilitate a clear understanding of the algorithm's workflow, Fig.~\ref{fig:esquema} provides a schematic overview of its main steps and data flow---these are detailed in the following sections.

\section{Evidential Grid and Particle Representation}
\label{sec:representation}

This section describes the set of possible hypotheses defined for the evidential grid, and the cells' dynamic state and particle population.

\subsection{Grid Representation with Evidential Frame of Discernment}
\label{sec:grid_representation}

The evidential occupancy grid $\mathcal{G}$ distinguishes between (i)~occupied--free, (ii)~dynamic--static, and (iii)~drivable--non-drivable.
The occupancy state is the primary criterion for describing the environment, while the others represent semantic information associated with this occupancy status. 

In this way, the classic occupancy FoD $\Omega^{occ} = \{O, F\}$ is refined into the proposed FoD:
\begin{equation}
\begin{array}{l}
    \Omega = \{M, S, D, N \} \\
\end{array}
\end{equation}

\noindent with the next set of individual hypotheses considered:
\begin{itemize}
    \item $\{M\}$: occupied-dynamic space, i.e. moving.
    \item $\{S\}$: occupied-static space.
    \item $\{M, S\}$: occupied-dynamic or occupied-static, i.e., occupied space (with unknown dynamics).
    \item $\{D\}$: free-drivable space.
    \item $\{N\}$: free-non-drivable space.
    \item $\{D, N\}$: free-drivable or free-non-drivable, i.e., free space (with unknown drivability).
    \item $\{M, D\}$: occupied-dynamic or free-drivable space, i.e., passable-drivable.
    \item $\{M, N\}$: occupied-dynamic space or free-non-drivable, i.e., passable-non-drivable.
    \item $\{M, D, N\}$: occupied-dynamic or free space, i.e., passable (with unknown drivability).
    \item $\{\Omega\}$: unknown state, i.e. either occupied or free.
\end{itemize}
\noindent the rest of hypotheses of $2^\Omega$ are considered as conflicting by definition~\cite{2018_Steyer_grid, 2024_Victor_LG}.  

As can be noticed, the supersets corresponding to the occupied ($\{M, S\}$) and free ($\{D, N\}$) space model the cases where there is uncertainty on their classification. This allows the integration of unclassified input data, and, in the absence of semantic input data, enables the reduction to classic occupancy grid modeling. Also, the combination of occupied-dynamic and free-based hypotheses ($\{M, D\}$, $\{M, N\}$, and $\{M, D, N\}$) is interpreted as the passable area (either free or occupied by a dynamic obstacle) with the corresponding estimated drivability state.

In sum, $\mathcal{G}$ is described by the next evidence masses:
\begin{equation}
    \begin{split}
        \mathcal{G} = & [m(M), m(S), m(MS), m(D), m(N), m(DN), \\ 
        & m(MD), m(MN), m(MDN), m(\Omega)]^T
    \end{split}
\end{equation}
\noindent which are defined for all cells $c \in \mathcal{G}$.

\subsection{Dynamic State and Particle Filter}
\label{sec:dyn_state_and_particle_filter}

In addition to the evidential representation, a dynamic state is modeled for occupied cells. Static obstacles are assumed to have zero velocity, whereas dynamic obstacles have an unknown and time-varying velocity. This unknown dynamic state is modeled using a particle filter.

In this way, a set of particles $\mathcal{P}$ is distributed across cells that can be occupied by dynamic obstacles, i.e., $m(M) > 0$ or $m(MS) > 0$. Considering both hypotheses allows modeling the dynamic state without directly depending on the convergence of the semantic information, and even allows it when such information is missing.

The state of a particle $\rho$ is described by:
\begin{equation}
    s_\rho = \left[p_x, p_y, v_x, v_y, \omega, \beta_M, \beta_{MS}\right]
\end{equation}
\noindent being $[p_x, p_y]$~the 2D position, $[v_x, v_y]$~a 2D velocity vector, $\omega$~the particle's weight, $\beta_M$ and $\beta_{MS}$~two variables used to assist the occupancy prediction. 

Particles can move across the grid cells. However, at each time step, they are linked to the cell within which they are located through the variables $\omega$, $\beta_M$, and $\beta_{MS}$.

The weights of the set of particles $\mathcal{P}^c$ within the cell $c$ are associated with the potential existence of a dynamic obstacle by fulfilling the relationship:
\begin{equation}
    \label{eq:weight}
    m^c(M) + m^c(MS) = \sum_{\rho \in \mathcal{P}^c} \omega^\rho
\end{equation}
\noindent As a result, particles are associated with both occupied-dynamic ($\{M\}$) and occupied ($\{M, S\}$) hypotheses---assuming that they model the same obstacle, with the occupied hypothesis reflecting uncertainty in the classification.

Variables $\beta_M$ y $\beta_{MS}$ have similar relationships: 
\begin{equation}
    \label{eq:part_mD}
    \beta_{M}^\rho = m^c(M) \cdot (|\mathcal{P}^c|)^{-1}
\end{equation}
\begin{equation}
    \label{eq:part_mDS}
    \beta_{MS}^\rho = m^c(MS) \cdot (|\mathcal{P}^c|)^{-1}
\end{equation}
\noindent However, in these cases, they represent a portion of the individual masses $m^c(M)$ and $m^c(MS)$.  Moreover, the quantity of this portion is the same for every particle within the cell---i.e., it is proportional to the number of particles in cell $c$.

The dynamic state of a cell, considering the particles within it, is computed as:
\begin{equation}   
    \label{eq:part_dynamic_state}
    \pmb{v}^c = \left(\sum_{\rho \in \mathcal{P}^c} \omega^\rho\right)^{-1} \sum_{\rho \in \mathcal{P}^c} \pmb{v}^\rho \cdot \omega^\rho
\end{equation}

\section{DDOG Filtering Over-Time}
\label{sec:filtering}

As introduced in Section~\ref{sec:overview}, the proposed DDOG follows an observation--prediction--update procedure. This section describes the corresponding steps for the grid and particles.

\subsection{Observation Step}
\label{sec:DDOG_observation_step}

In each iteration, the latest information captured by the sensors is used to calculate an observed grid $\mathcal{G}_{z, t}$ of the environment at time instant $t$, which will then be used to update the filtered estimation.

As introduced in Section~\ref{sec:overview}, the observation is done in terms of occupancy and semantic information. Moreover, the occupancy state is the core description of the environment, while the semantics is an additional layer of information associated with it. Therefore, a standard evidential occupancy grid $\mathcal{G}_{z, t}^{occ}$ is first computed and then refined with semantic data:
\begin{equation}
    \begin{array}{l}
         m_{z, t}^c(M) = m_{z, t}^c(O^{occ}) \cdot \alpha_{z, t}^c(M) \\
         m_{z, t}^c(S) = m_{z, t}^c(O^{occ}) \cdot \alpha_{z, t}^c(S) \\
         m_{z, t}^c(M, S) = m_{z, t}^c(O^{occ}) \cdot \left(1 - \alpha_{z, t}^c(M) - \alpha_{z, t}^c(S)\right)\\
         \\
         m_{z, t}^c(D) = m_{z, t}^c(F^{occ}) \cdot \alpha_{z, t}^c(D) \\
         m_{z, t}^c(N) = m_{z, t}^c(F^{occ}) \cdot \alpha_{z, t}^c(N) \\
         m_{z, t}^c(D, N) = m_{z, t}^c(F^{occ}) \cdot \left(1 - \alpha_{z, t}^c(D) - \alpha_{z, t}^c(N)\right)\\
    \end{array}
\end{equation}
\noindent with:
\begin{equation}
    \alpha_{z, t}^c(M) + \alpha_{z, t}^c(S) \in [0, 1]
\end{equation}
\begin{equation}
    \alpha_{z, t}^c(D) + \alpha_{z, t}^c(N) \in [0, 1]
\end{equation}
\noindent where $m_{z, t}^c(O^{occ})$ and $m_{z, t}^c(F^{occ})$ are occupancy observed masses, $\alpha_{z, t}^c(M)$, $\alpha_{z, t}^c(S)$, $\alpha_{z, t}^c(D)$ and $\alpha_{z, t}^c(N)$ are normalized semantic confidence values for labels \textit{dynamic}, \textit{static}, \textit{drivable} and \textit{non-drivable}, respectively. For the sake of clarity and ease of understanding, the calculation of these variables is detailed in Section~\ref{sec:LiDAR_observed_grid}.

Notice that passable area-based hypotheses are not measurable as they are time-dependent; therefore, they are derived during the prediction step. 

\begin{figure}[!h]
    \centering
    \includegraphics[width=0.98\columnwidth]{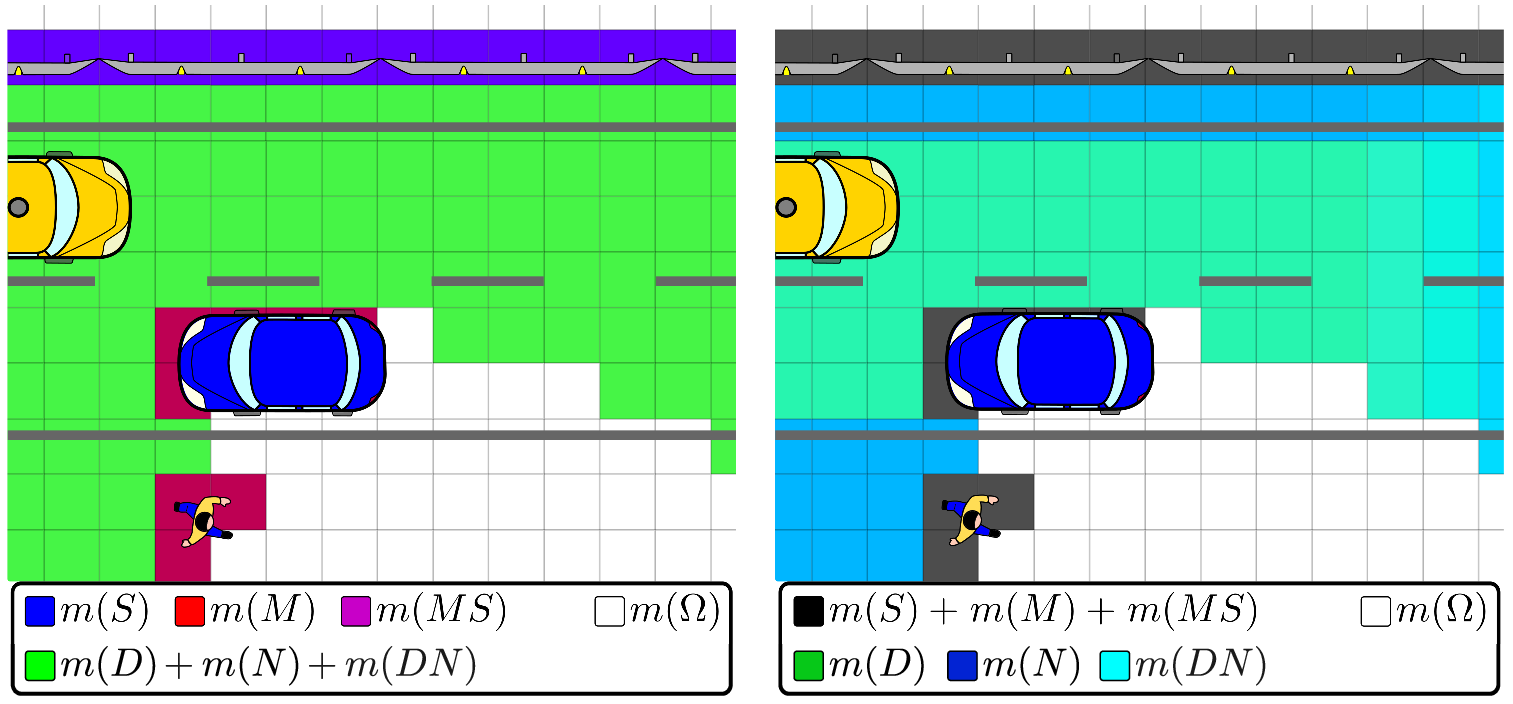}
    \caption{Observed grid illustrative example. }
    \label{fig:ejemplo_DDOG_observation}
\end{figure}

Fig.~\ref{fig:ejemplo_DDOG_observation} shows an illustrative example of an observed evidential grid.

\subsection{Prediction Step}
\label{sec:prediction}
The prediction step computes the corresponding predicted grid $\widehat{\mathcal{G}}_{t}$ and particle set $\widehat{\mathcal{P}}_{t}$ from the last environment estimation performed at $t-1$.

During this prediction step, temporal uncertainty and obstacles' displacement are considered. These are modeled differently for each hypothesis, depending on their semantic meaning and dynamic state. Moreover, given the relationship between particles and occupied masses, both are predicted jointly.

\subsubsection{Occupied Hypotheses and Particle Prediction}

For occupied hypotheses, static obstacles are assumed to remain in the same location, while dynamic or unknown dynamic state obstacles may change their position. Therefore, their prediction is performed differently.

The displacement of the occupied-dynamic and occupied hypotheses is modeled using particles. As introduced in Section~\ref{sec:representation}, particles can move along the grid cells, and they store a portion of the cell's $m(M)$ and $m(MS)$. Therefore, the previous particle population $\mathcal{P}_{t-1}$ is predicted at instant $t$ using a constant velocity model and additive Gaussian noise. Then, given particles' new positions, the predicted masses for $\{M\}$ and $\{M, S\}$ are calculated as: 
\begin{equation}
    \overline{m}_t^c(M) = \mathpzc{F}_{M} \cdot \min \left( 1, \sum_{\rho \in \widehat{\mathcal{P}}^c_t} \beta_{M}^\rho \right)
\end{equation}
\begin{equation}
    \overline{m}_t^c(MS) = \mathpzc{F}_{MS} \cdot \min \left( 1, \sum_{\rho \in \widehat{\mathcal{P}}^c_t} \beta_{MS}^\rho \right)
\end{equation}
\noindent where $\mathpzc{F}_{M}$ and $\mathpzc{F}_{MS}$ $\in (0, 1)$ are design parameters that model the temporal uncertainty defined for each hypothesis.
This prediction could result in cells having predicted masses exceeding the maximum value of 1; therefore, the summation is limited to 1. 
For the same reason, the sum of the occupied masses can exceed the value 1, in which case they have to be readjusted. This potential need for readjustment is denoted by the notation $\overline{m}$.

In contrast, static obstacles are modeled with zero velocity. Therefore, occupied-static masses are maintained in the same cell during prediction. The temporal uncertainty is considered using factor $\mathpzc{F}_{S} \in (0, 1)$:
\begin{equation}
    \overline{m}_t^c(S) = \mathpzc{F}_{S} \cdot m_{t-1}^c(S)
\end{equation}

The final predicted occupied masses are computed as follows:
\begin{equation}
    \begin{array}{l}
         \widehat{m}_t^c(M) = \overline{m}_t^c(M) \cdot f_{occ} \\
         \widehat{m}_t^c(S) = \overline{m}_t^c(S) \cdot f_{occ}
         \\
         \widehat{m}_t^c(MS) = \overline{m}_t^c(MS) \cdot f_{occ} \\
    \end{array}
\end{equation}
\noindent where:
\begin{equation}
    \label{eq:pred_occ_adjust_DS} 
    f_{occ} = 
    \left \{
    \begin{array}{ll}
         1, & \text{if } \alpha_{occ} \leq \mathpzc{T}_{occ} \\
    \mathpzc{T}_{occ} / \alpha_{occ} , & \text{otherwise}
    \end{array}
    \right .
\end{equation}
\begin{equation}
    \alpha_{occ} = \overline{m}_t^c(S) + \overline{m}_t^c(M) + \overline{m}_t^c(MS)
\end{equation}
\noindent being $\mathpzc{T}_{occ} \in (0, 1)$ the maximum value allowed for the sum of occupied masses, defined to avoid saturation.

Lastly, to comply with the relationship between particles and grid cells, particles' weights $\omega$ are normalized to satisfy (\ref{eq:weight}), and variables $\beta_{M}$ and $\beta_{MS}$ are recomputed using equations (\ref{eq:part_mD}) and (\ref{eq:part_mDS}).

\subsubsection{Free and Passable Hypotheses Prediction}

Free and passable hypotheses have no movement, thus, only the temporal uncertainty is considered. 

Due to the dynamic nature of driving scenarios, the permanence of free space across iterations is considered unreliable---a dynamic obstacle may have moved into it. Therefore, no evidence of free space is derived during the prediction step. Instead, it is transferred to the passable space, which, in contrast, is considered reliable over time. 

In this way, the predicted masses for the free space hypotheses are set to zero:
\begin{equation}    
    \widehat{m}_t^c(D) = \widehat{m}_t^c(N) = \widehat{m}_t^c(DN) = 0
\end{equation}
\noindent and the predicted masses for the passable hypotheses are maintained and increased with the previous free space:
\begin{equation}
    \begin{array}{l}
        \overline{m}_t^c(MD) = \mathpzc{F}_{P} \cdot \left(m_{t-1}^c(MD) + m_{t-1}^c(D)\right) \\
        \overline{m}_t^c(MN) = \mathpzc{F}_{P} \cdot \left(m_{t-1}^c(MN) + m_{t-1}^c(N)\right) \\
        \overline{m}_t^c(MDN) = \mathpzc{F}_{P} \cdot \left(m_{t-1}^c(MDN) + m_{t-1}^c(DN)\right) \\
    \end{array}
\end{equation}
\noindent being $\mathpzc{F}_{P} \in (0, 1]$ a design parameter that models the temporal uncertainty defined for passable space.

The passable space is affected by dynamic obstacles either moving into it or releasing it. Therefore, $\overline{m}_t^c(MD)$, $\overline{m}_t^c(MN)$ and $\overline{m}_t^c(MDN)$ are adjusted considering the predicted occupied space. In case of an obstacle moving into it, the passable hypotheses are constrained. In case of an obstacle leaving a previously estimated passable area, its value is increased:
\begin{equation}
    \begin{array}{l}
        \widehat{m}_t^c(MD) =  \overline{m}_t^c(MD) \cdot f_{pass} \\
        \widehat{m}_t^c(MN) =  \overline{m}_t^c(MN) \cdot f_{pass} \\
        \widehat{m}_t^c(MDN) =  \overline{m}_t^c(MDN) \cdot f_{pass} \\
    \end{array}    
\end{equation}
\noindent where:
\begin{equation}
    f_{pass} = \min \left(1 - \varphi_{occ},\ \alpha_{pass} + \varphi_{occ}^{loss} \right) \cdot (\alpha_{pass})^{-1}
\end{equation}
\noindent being:
\begin{equation}
    \alpha_{pass} = \overline{m}_t^c(MD) + \overline{m}_t^c(MN) + \overline{m}_t^c(MDN)
\end{equation}
\begin{equation}
    \varphi_{occ} = \widehat{m}_t^c(M) + \widehat{m}_t^c(S) + \widehat{m}_t^c(MS)
\end{equation}
\begin{equation}
    \resizebox{0.99\columnwidth}{!}{$\varphi_{occ}^{loss} = \max \left(0,\ m_{t-1}^c(S) + m_{t-1}^c(M) + m_{t-1}^c(MS) - \varphi_{occ}\right)$}
\end{equation}

Ideally, $\varphi_{occ}^{loss}$ should only consider $\{M\}$ as it is the evidence of dynamic obstacles. However, in this work, the three occupied hypotheses are used to minimize the impact of dynamic/static classification uncertainty.

\begin{figure}[!h]
    \centering
    \includegraphics[width=0.98\columnwidth]{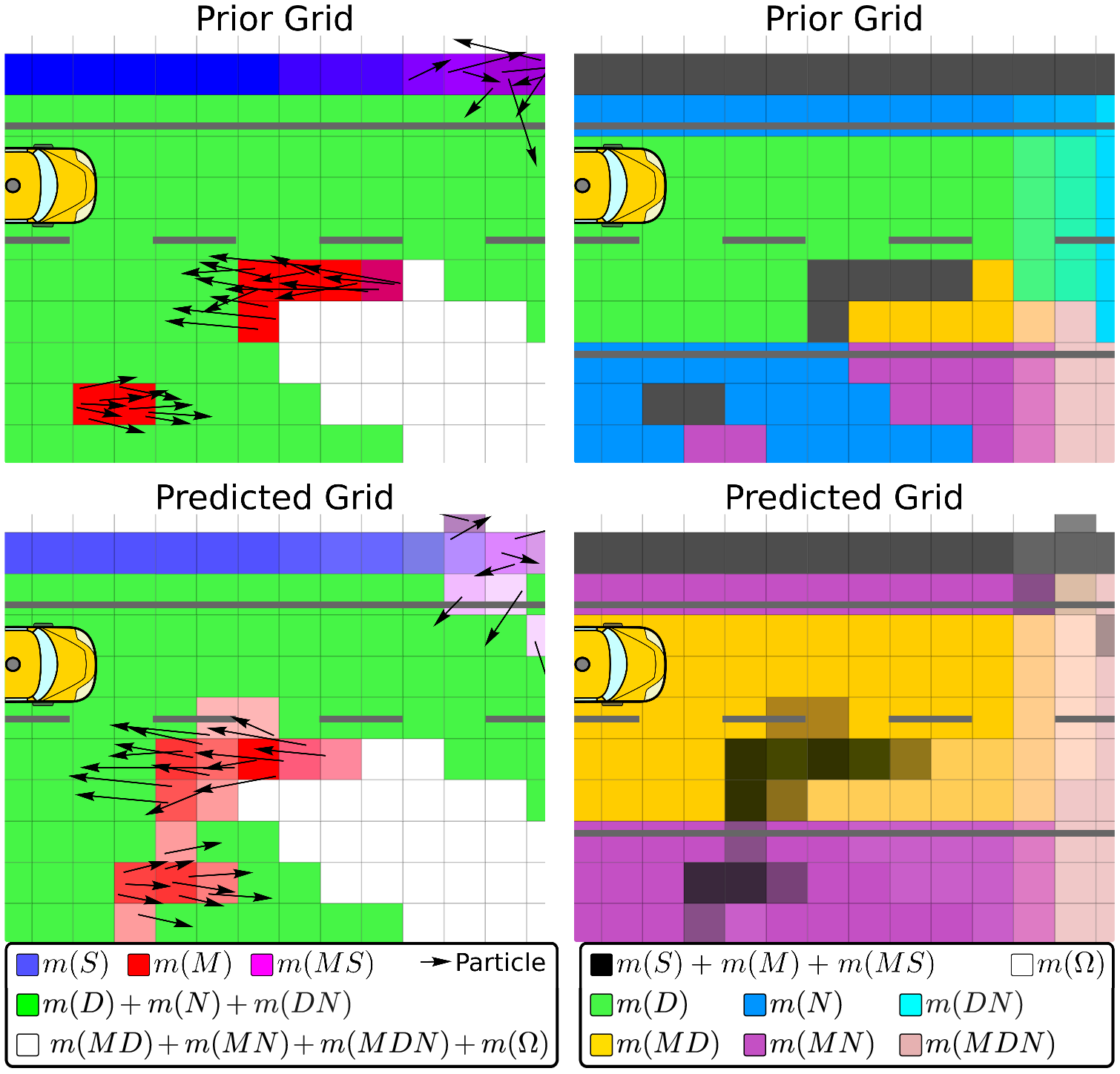}
    \caption{Predicted grid illustrative example.}
    \label{fig:ejemplo_DDOG_prediction}
\end{figure}

Figure \ref{fig:ejemplo_DDOG_prediction} provides an illustrative example of this prediction procedure.

\subsection{Grid Update Step}
\label{sec:grid_up}

The predicted grid $\widehat{\mathcal{G}}_t$ is combined with the observed grid $\mathcal{G}_{z,t}$ resulting in the updated grid $\mathcal{G}_{t}$. This combination is performed by intersecting the hypotheses of both grids using the conjunctive rule of combination \cite{1990_Smets}: 
\begin{equation}
    \label{eq:conjunctive}
    m_{1\cap2}(A) = \sum_{B \cap C = A} m_1(B) \cdot m_2(C) \ \ \ A \subseteq \Omega
\end{equation}

The intersections resulting in the empty set are interpreted as the conflict mass $\mathpzc{K}$:
\begin{equation}
    \mathpzc{K} = \sum_{B \cap C = \emptyset} m_1(B) \cdot m_2(C)
\end{equation}
\noindent Multiple approaches for managing this conflict mass exist. For example, it can be used as a normalization factor \cite{DST_Shafer}, assigned to the total ignorance set \cite{1987_Yager}, to the union set \cite{1992_Dubois}, or assigned based on expert knowledge \cite{2018_Steyer_grid, 2024_Victor_LG, 2015_Kurdej}. 
Seeking to leverage the semantic concepts of the labels, the latter strategy is selected in this work. 

Notice that the predicted grid $\widehat{\mathcal{G}}_t$ has only occupied- and passable-related hypotheses with values different from zero, while the observed grid $\mathcal{G}_{z,t}$ has only occupied-related and free-related hypotheses.  
From the combination of these hypotheses, five types of conflicts are defined and distributed differently:
\begin{itemize}
    \item The conflict between occupied-static and occupied-dynamic hypotheses:
    \begin{equation}
        \mathpzc{K}_o = \widehat{m}_t(M) \cdot m_{z,t}(S) + \widehat{m}_t(S) \cdot m_{z,t}(M)
    \end{equation}
    \noindent is assigned to the superset $\{M, S\}$, thus preserving the notion of occupied space:
    \begin{equation}
        m_t(MS) \leftarrow \mathpzc{K}_{o}
    \end{equation}
    
    \item The conflict between predicted passable-related hypotheses and observed free-related hypotheses with different drivability:
    \begin{equation}
        \mathpzc{K}_{pf} = \widehat{m}_t(MD) \cdot m_{z,t}(N) + \widehat{m}_t(MN) \cdot m_{z,t}(D)
    \end{equation}
    \noindent is assigned to the super set $\{D, N\}$ as the drivability is uncertain, but the free space status is feasible and just observed: 
    \begin{equation}
        m(MD_t) \leftarrow \mathpzc{K}_{pf}
    \end{equation}

    \item The conflict between the predicted occupied-static hypothesis and observed free-related hypotheses:
    \begin{equation}
        \mathpzc{K}_{sf} = \widehat{m}_t(S) \cdot \left(m_{z,t}(D) + m_{z,t}(N) + m_{z,t}(DN) \right)
    \end{equation}
    \noindent is assigned partially to the unknown set $\Omega$, as it is a temporally inconsistent transition, and partially to the occupied-static hypothesis $\{S\}$ to minimize the loss of accumulated occupied-static evidence due to wrong free observations: 
    \begin{equation}
        \begin{array}{l}
             m_t(\Omega) \leftarrow 0.5 \cdot \mathpzc{K}_{sf} \\
             m_t(S) \leftarrow 0.5 \cdot \mathpzc{K}_{sf}
        \end{array}        
    \end{equation} 
    
    \item The conflict between predicted occupied-dynamic or occupied hypotheses and observed free-related hypotheses: 
    \begin{equation}
        \begin{array}{l}
            \mathpzc{K}_{md} = (\widehat{m}_t(M) + \widehat{m}_t(MS) ) \cdot m_{z,t}(D)\\
            \mathpzc{K}_{mn} = (\widehat{m}_t(M) + \widehat{m}_t(MS) ) \cdot m_{z,t}(N)\\
            \mathpzc{K}_{mdn} = (\widehat{m}_t(M) + \widehat{m}_t(MS) ) \cdot m_{z,t}(DN)\\
        \end{array}
    \end{equation}
    \noindent is assigned partially to the free-related hypotheses, assuming that an observation is more reliable than the prediction of a displacement (particles' movement), and partially to the unknown hypothesis $\Omega$ to account for noisy observations:
    \begin{equation}
        \begin{array}{l}
             m_t(\Omega) \leftarrow 0.5 \cdot (\mathpzc{K}_{md} + \mathpzc{K}_{mn} + \mathpzc{K}_{mdn}) \\
             m_t(D) \leftarrow 0.5 \cdot \mathpzc{K}_{md} \\
             m_t(N) \leftarrow 0.5 \cdot \mathpzc{K}_{mn} \\
             m_t(DN) \leftarrow 0.5 \cdot \mathpzc{K}_{mdn} 
        \end{array}        
    \end{equation}
    
    \item The conflict between the observed occupied-static hypothesis and the predicted passable-related hypotheses:
    \begin{equation}
        \mathpzc{K}_{ps} = (\widehat{m}_t(MD) + \widehat{m}_t(MN) + \widehat{m}_t(MDN)) \cdot m_{z, t}(S)
    \end{equation}
    \noindent is assigned to the unknown hypothesis $\{\Omega\}$ as it is temporally inconsistent:
    \begin{equation}
        \begin{array}{l}
             m_t(\Omega) \leftarrow \mathpzc{K}_{ps} 
        \end{array}        
    \end{equation}
\end{itemize}

In addition to this semantic-based conflict distribution, particular attention should be given to the outcome derived from intersecting certain hypotheses with the conjunctive rule.
The intersection between observed occupied space ($\{M,S\}$) and predicted passable space ($\{M,D\}$, $\{M,N\}$, and $\{M,D,N\}$) results in new occupied-dynamic space $\{M\}$. This captures the notion that newly observed occupied space appears in a region previously perceived as free, it has moved into that region. 
Similarly, the intersection between observed free-related space ($\{D\}$, $\{N\}$, and $\{D,N\}$) and predicted passable-related space with according drivability, confirms the observed free space evidence, thereby allowing its proper representation.

\begin{figure}[!h]
    \centering
    \includegraphics[width=0.98\columnwidth]{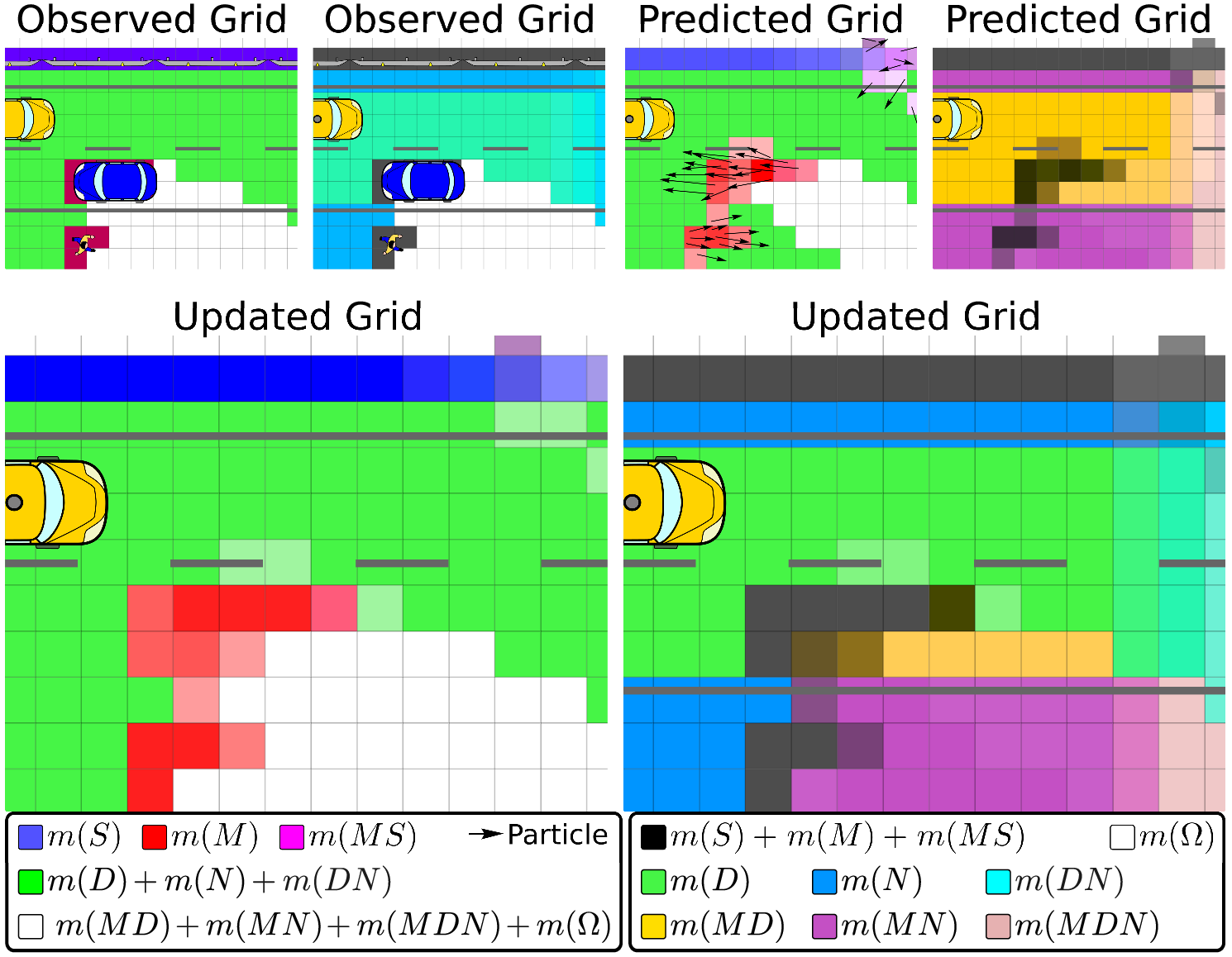}
    \caption{Updated grid illustrative example. }
    \label{fig:ejemplo_DDOG_update}
\end{figure}

Fig.~\ref{fig:ejemplo_DDOG_update} shows an illustrative example of this evidential grid update.

\subsection{Particle Update and New Set Computation}

After the evidential grid update, particles are weighted considering the new occupied masses, and a new set ($\mathcal{P}_t$) is computed through resampling and creation of new ones. 

As introduced in Section~\ref{sec:dyn_state_and_particle_filter}, particles' weights are linked to the masses $m(M)$ and $m(MS)$ through (\ref{eq:weight}).
Therefore, this relationship is used to update already existing particles (persistent particles) and manage the creation of new ones (new particles). 

To compute how much of the sum of $m_t(M)$ and $m_t(MS)$ is assigned to persistent and new particles \mbox{($\rho_p$ and $\rho_n$ respectively)}, an adaptation of the proposal of \cite{2015_Nuss} is used:
\begin{equation}
    \label{eq:ratio_new_per}
    \frac{\varrho_n^c}{\varrho_p^c} = \gamma \frac{m_t^c(M) + m_t^c(MS)}{\widehat{m}_t^c(M) + \widehat{m}_t^c(MS)}, \ \widehat{m}_t^c(M) + \widehat{m}_t^c(MS) > 0
\end{equation}
\begin{equation}
    \label{eq:sum_new_per}
    \varrho_p^c + \varrho_n^c = m_t^c(M) + m_t^c(MS)
\end{equation}
\noindent where $\varrho_p^c$ and $\varrho_n^c$ correspond to the sum of weights of persistent and new particles, respectively, and $\gamma \in (0, 1)$ is a design parameter that controls the amount assigned to new particles. 

In case no particles are predicted into the cell ($\widehat{m}_t^c(M) + \widehat{m}_t^c(MS) = 0$), the entire updated masses are assigned to new particles. In case predicted masses are above zero, the combination of (\ref{eq:ratio_new_per}) and (\ref{eq:sum_new_per}) yields:
\begin{equation}
    \varrho_n^c = \resizebox{.73\hsize}{!}{$\frac{\gamma \cdot \left(m_t^c(M) + m_t^c(MS)\right)^2}{\widehat{m}_t^c(M) + \widehat{m}_t^c(MS) + \gamma \cdot \left(m_t^c(M) + m_t^c(MS)\right)}$}
\end{equation}
\begin{equation}
    \varrho_p^c = m_t^c(M) + m_t^c(MS) - \varrho_n^c
\end{equation}

Given $\varrho_p$, the weights of persistent particles are updated. As every particle inside the cell is equally spatially probable, the update is performed as follows:
\begin{equation}
    \omega_t^{\rho_p} = \widehat{\omega}_t^{\rho_p} 
    \cdot \varrho_p^c 
    \cdot \left(\sum_{{\varsigma} \in \mathcal{\widehat{P}}_t^c} \widehat{\omega}_t^{\varsigma}\right)^{-1} , \ \ \forall {\rho_p} \in \mathcal{P}_t^c
\end{equation}

This update strategy is able to converge toward the real velocity, as particles with approximately correct velocity vectors will move into the new locations of observed occupied-dynamic and occupied hypotheses over time, and, in consequence, maintain high weights.  
In contrast, particles that move into occupied-static, free or unknown cells will obtain low weights and have less chance to be selected during the resampling step. 

The number of new particles spread in each cell and their corresponding weights are computed based on $\varrho_n$. The total number of new particles $\zeta_n^{total}$ is a design parameter constant over time. These new particles are distributed along cells proportionally to $\varrho_n^c$ and the total amount $\sum_{c \in \mathcal{G}} \varrho_n^c$. They are initialized with random positions within the cell and random velocity vectors. New particles' weights are set equally for all new particles within the cell:
\begin{equation}
    \omega_t^{\rho_n} = \frac{\varrho_{n}^c}{\eta_n^c}
\end{equation}
\noindent being $\eta_n^c$ the number of new particles in cell $c$.

Once the persistent particles have been updated and the new particles generated, the new set of particles is calculated by performing a weighted random resampling---particles with higher weights have more chances to be chosen. 
For implementation reasons, the total number of particles is constant. The weights of all particles within the same cell are adjusted and equalized to satisfy the relationship (\ref{eq:weight}) and variables $\beta_M$ and $\beta_{MS}$ are recalculated using (\ref{eq:part_mD}) and (\ref{eq:part_mDS}).

\section{LIDAR-based Observed Grid}
\label{sec:LiDAR_observed_grid}

As explained in Section~\ref{sec:DDOG_observation_step}, the observed grid $\mathcal{G}_{z,t}$ is computed by first calculating a standard occupancy grid and then refining the occupied and free space using semantic information. 

This section presents the computation of the observed grid using only LiDAR data.

\subsection{Occupancy Calculation}

Several strategies can be found in the literature to generate an observed occupancy grid from the last LiDAR scan data. See, for example, \cite{2017_Rakotovao, thrun, 2023_victor_comparison} for related reviews and analyses. 

In this work, an approach similar to the one introduced in \cite{2011_Moras} is used. Briefly explained, for each LiDAR sensor, a polar occupancy evidential grid is computed, modeling cells close to obstacle LiDAR impacts as occupied, and cells between the LiDAR and the first impact as free. Then, the resulting polar grids are transformed into Cartesian grids referenced to the ego-vehicle frame and fused using Dempster's rule of combination.

\subsection{Semantic Data Calculation}

The semantic information is computed by analyzing LiDAR point cloud features and the temporal evolution of the evidential grid itself.

\subsubsection{Occupied Space Semantics}

Occupied dynamic--static classification is achieved separately for dynamic and static cells.

For static cells, the evolution of occupied space over time is analyzed. Inspired by \cite{2018_Steyer_grid, 2015_Kurdej}, cells consistently perceived as occupied over time are assumed to correspond to static obstacles. Therefore, an occupied accumulation grid $\mathcal{G}_\mathcal{A}$ is calculated such that:
\begin{equation}
    \mathcal{A}^c = \left \{ 
    \begin{array}{ll}
        \mathcal{A}^c + \mathpzc{v}_O & \text{if } m_{z,t}^c(O^{occ}) > \mathpzc{T}_O^\mathcal{A} \land m_{z,t}^c(F^{occ}) \leq \mathpzc{T}_F^\mathcal{A} \\
        \mathcal{A}^c - \mathpzc{v}_F & \text{if } m_{z,t}^c(F^{occ}) > \mathpzc{T}_F^\mathcal{A} \\
        \mathcal{A}^c - \mathpzc{v}_U & \text{otherwise} \\
    \end{array}
    \right.
\end{equation}
\noindent being $\mathcal{A}^c$ the occupied accumulated value for cell $c$, $\mathpzc{v}_O$, $\mathpzc{v}_F$ and $\mathpzc{v}_U$ increment or decrement occupancy values, and $\mathpzc{T}_O^\mathcal{A}$ and $\mathpzc{T}_F^\mathcal{A}$ threshold values that denote when observed occupied or free space evidence is reliable.

Given the accumulated occupancy grid, the probability of an occupied cell being static is computed as:
\begin{equation}
    \alpha_{z, t}^c(S) = \min\left(\alpha_S^{max}, \ \max\left(0, \ \frac{\mathcal{A}^c - \mathcal{A}_{min}}{\mathcal{A}_{max} - \mathcal{A}_{min}}\right) \right)
\end{equation}
\noindent with $\alpha_S^{max} \in (0, 1]$ a design parameter that denotes the maximum confidence.

To classify cells as dynamic, the dynamic state estimation of the proposed DDOG is used---recall that particles are spread in both occupied-dynamic cells and occupied with unknown dynamic cells. Therefore, similarly to \cite{2018_Gies, 2017_Nuss_Tesis}, the Mahalanobis distance relative to zero is calculated. This calculation can be done directly at \mbox{cell-level}. However, to reduce noise and homogenize the classification of cells belonging to the same object, a clustering step is first applied and, then, the Mahalanobis distance $D_{mahal}$ is computed considering the average dynamic state of the clustered cells---see \cite{2023_Victor_framework} for clustering details.

The probability of an occupied cell of being dynamic is computed using:
\begin{equation}
    \alpha_{z, t}^c(M) = \min \left(\alpha_M^{max}, \ \frac{D_{mahal} }{\mathpzc{T}_{mahal}}\right)
\end{equation}
\noindent being $\mathpzc{T}_{mahal}$ a threshold that confirms dynamic evidence.

Since this analysis relies on the DDOG's own estimation, it is performed at each iteration after the update step, but it is applied during the observation step of the following iteration. The evidence is predicted between iterations using particles, similarly to ($\ref{eq:part_mD}$) and ($\ref{eq:part_mDS}$).

Lastly, as the analysis is performed separately for the dynamic and static labels, the resulting sum of the probabilities may exceed 1. In that case, they are normalized to 1. 

\subsubsection{Free Space Semantics}

The classification of the drivable area is done following the method proposed in \cite{JL_LOGICplus}. The method consists of modeling the drivability of the environment by extracting local and non-local features from the LiDAR point cloud. That is achieved through the computation of four different grids:
 
\begin{itemize}
    \item Channel Drivability Grid: First, the point cloud is analyzed by taking advantage of the order of the points present in their channels. Channels are sets of points that share the same azimuth angle from the LiDAR and are ordered from closest to farthest distance. Based on that knowledge, geometric features derived from the relations between points are extracted and used to assign one of four labels: \textit{road}, \textit{curb}, \textit{sidewalk}, or \textit{obstacle}. This information is then evaluated in drivability terms and rasterized onto a grid.
    
    \item Layer Drivability Grid: In parallel to the previous drivability estimation, the Layer Drivability is inferred by studying points grouped by layers. Layers are sets of points that share the same vertical angle from the LiDAR. This drivability estimation relies on a geometrical analysis of angular relations between adjacent points in a layer by computing their curvature and finding curbs in the outliers. The result is then rasterized onto a grid in a similar manner to the Channel Drivability Grid.

    \item Angular Drivability Grid: While the two previous techniques extract local features from the point cloud, the Angular Drivability leverages spatial filtering to fill gaps between LiDAR scans and checks for angular continuity to infer drivable area. This is achieved by rasterizing the point cloud onto a grid, interpolating the height of the missing cells and measuring their slope gradient.
    
    \item Intensity Drivability Grid: This grid is computed by analyzing the reflectivity information associated with each point of the point cloud. It takes advantage of the fact that roads have an average reflectivity lower than their surroundings. The raw intensity values of each point are analyzed and translated into drivability before being rasterized onto the grid.
\end{itemize}

These four grids model drivability information through a probability of being drivable and an associated confidence value that allows for intelligent additive fusion. The obtained final drivable probability and confidence are used to compute the required probabilities $\alpha_{z,t}^c(D)$ and $\alpha_{z,t}^c(N)$.

\section{Experimental Results}
\label{sec:results}

This section describes the set of experiments conducted to evaluate the utility and performance of the proposed approach. 
Both qualitative and quantitative evaluations are reported and benchmarked against those obtained in previous work \cite{JL_LOGICplus}, which is adopted as the baseline.

\subsection{Dataset}
\label{sec:dataset}

The evaluation is carried out using the Waymo Open Dataset \cite{waymo}. This dataset contains real sensor data from a variety of urban scenes with challenges for both obstacle and drivable space estimation.

For the calculation of the DDOG, the raw data captured by the five available LiDAR sensors, along with localization information, is utilized.

For the quantitative evaluation, the validation subset is used. It consists of 202 sequences of approximately 20 seconds long, comprising 200 sensor frames, for a total of 40,400 sensor frames. 
Metrics are computed using the ground truth (GT) information provided by the dataset: obstacle annotations (vehicles, pedestrians, cyclists, and traffic signs) are available for every frame, while the drivable area is defined by a map of roads and driveways.

\subsection{Qualitative Evaluation}

This section presents a qualitative evaluation to visually illustrate the results and highlight the capabilities of the proposed strategy.

First, the overall results obtained for a real-world scenario are displayed. Then, the dependence of performance on input semantic data is analyzed, followed by the performance improvements achieved through its inclusion. Lastly, the proposed method is compared with the baseline DDOG.

\subsubsection{Overall results}

\begin{figure}[htbp]
    \centering
    \includegraphics[width=0.95\columnwidth]{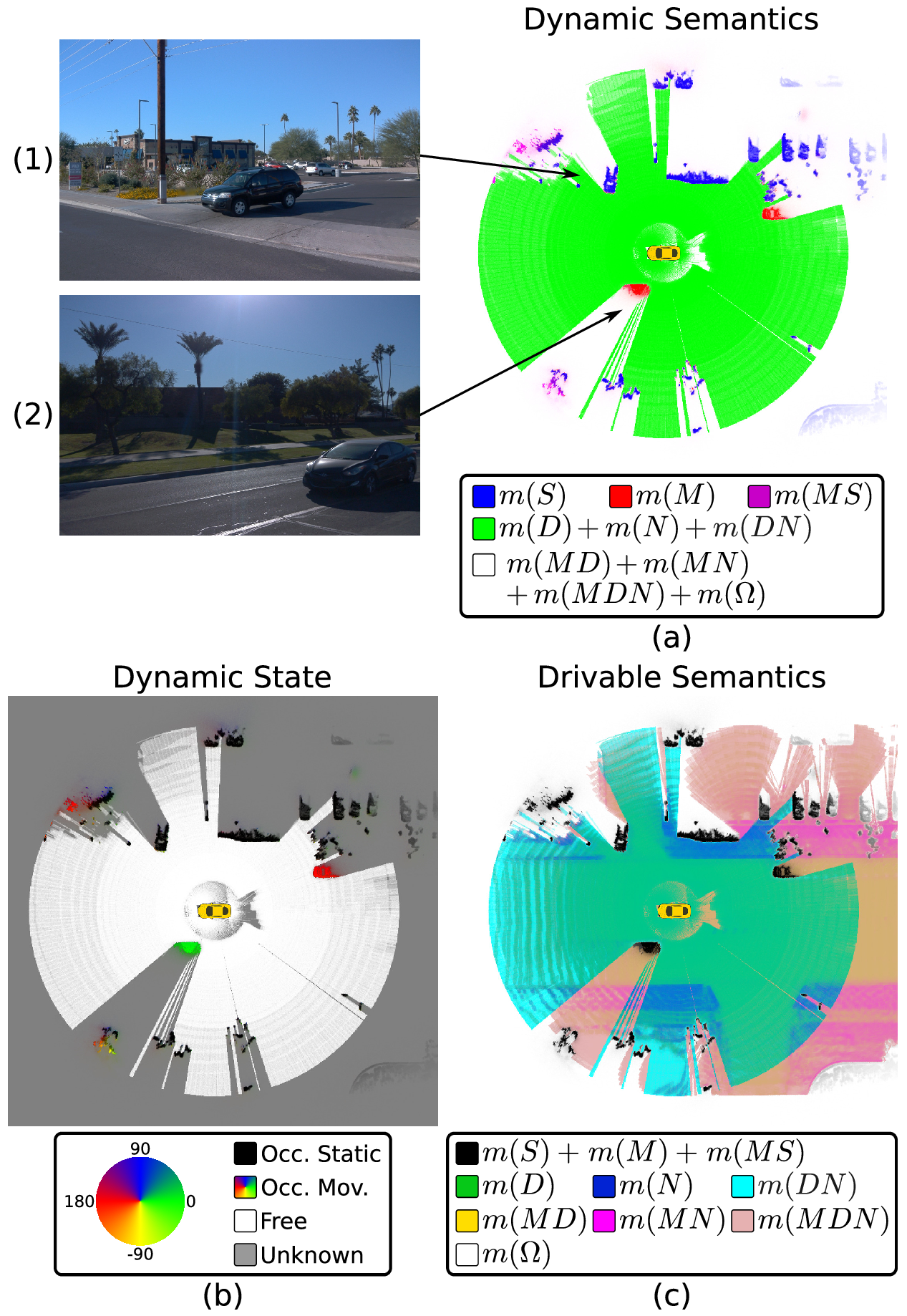}
    \caption{Proposed DDOG environment representation in a real-world scenario. }
    \label{fig:results_89}
\end{figure}

The first experiment (Fig.~\ref{fig:results_89}) illustrates the environment representation produced by the proposed DDOG using real data. The scene consists of an urban scenario with a variety of obstacles, and the ego-vehicle is driving along a wide road with branches on both sides. 

Fig.~\ref{fig:results_89}(a) shows the obtained occupied space semantic classification. As can be seen, the proposed DDOG is able to accurately distinguish between dynamic and static obstacles. The two vehicles driving along the road are completely marked as dynamic ($m(M)$)---e.g., the incoming vehicle (2)---while the remaining obstacles are classified as static ($m(S)$) or progressively converging towards this state---such as the stopped vehicle waiting to enter the road (1) and the newly detected roadside vegetation.

Fig.~\ref{fig:results_89}(b) also focuses on occupied space but depicts its dynamic state, using the classic occupancy grid representation with occupied cells colored according to their dynamic state. The color hue is selected based on the velocity orientation, while the brightness is defined by the velocity module and the occupied-static mass---i.e., static cells are drawn in black. 
In this way, the vehicles driving along the road appear in bright colors (velocities greater than zero), with different hues corresponding to $0^\circ$ (green) and $180^\circ$ (red), while the rest of the obstacles tend to black (zero velocity or close to it).

Lastly, Fig.~\ref{fig:results_89}(c) displays the estimated drivability semantics. As can be observed, the road is accurately modeled, with clearly defined borders and including both lateral exits. Moreover, the distinction between the currently observed free space ($m(D)$, $m(N)$ and $m(DN)$) and the previously modeled but currently unconfirmed free space---passable area ($m(MD)$, $m(MN)$ and $m(MDN)$)---is clearly visible in the areas left behind by the ego-vehicle or in regions occluded by obstacles (always preserving the corresponding drivability semantics).

\subsubsection{Semantic-based Dependencies and Enhancements}
\label{sec:experiment_2}

The current work can be viewed as a semantic extension of a DOG, introducing new dependencies and enabling additional capabilities. 
In this regard, as explained in Section~\ref{sec:introduction}, the proposed DDOG performs effectively in the absence of semantic input data, limiting the impact to the estimation of the missing semantic data itself. In comparison, when available, the semantic estimation over time not only provides an additional layer of environment information but also serves to guide and enhance the overall system performance.
Therefore, the second experiment aims to demonstrate these statements by comparing the obtained environment modeling with and without semantic input data.

\begin{figure}[!h]
    \centering
    \includegraphics[width=0.98\columnwidth]{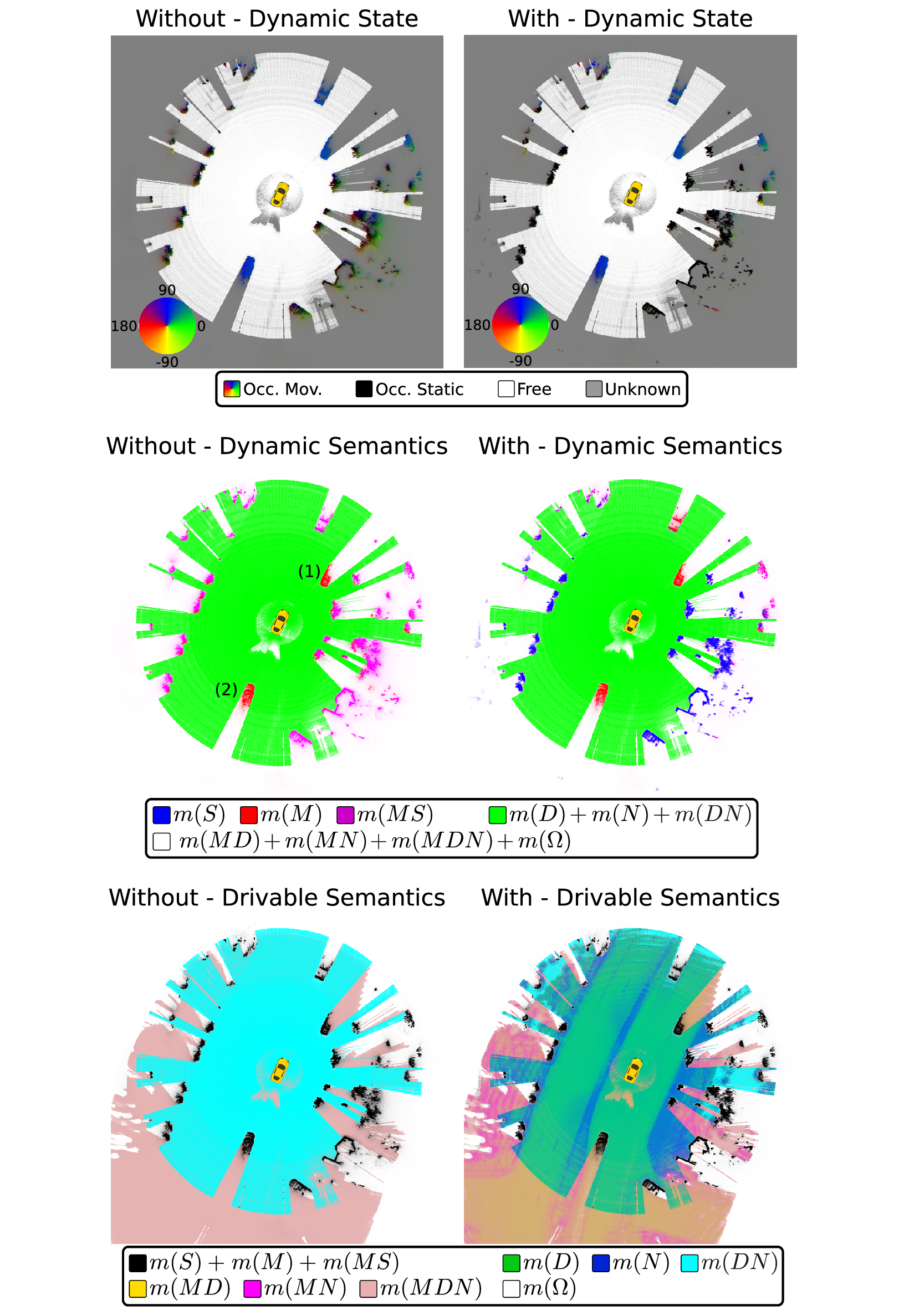}
    \caption{Environment estimation with and without semantic input data.}
    \label{fig:20_results}
\end{figure}

Fig.~\ref{fig:20_results} shows the environment estimations produced for a real-world urban scenario. The first row focuses on the occupancy and dynamic states (DOG-focused representation). As can be seen, for both, with and without semantic input data, an adequate and comparable estimation is achieved. Regarding occupancy, the main objectives are achieved: a clear and consistent distinction between occupied, free, and unknown space, as well as an accurate representation of obstacles' shapes, regardless of their type and form. Similarly, for obstacles' dynamic states, a coherent velocity is modeled for both of them: cells corresponding to moving vehicles exhibit high, homogeneous velocities (bright uniform color), while static obstacles present lower velocities with arbitrary orientations (varied darker colors).

In contrast, for the semantic estimation, the second and third rows of Fig.~\ref{fig:20_results}, significant differences can be observed. In the absence of semantic input data, the passable area is still modeled, but the derivation of the drivable area becomes infeasible, and the dynamic--static classification is severely limited. Only obstacles that enter into a space previously perceived as free, such as vehicles (1) and (2), can be identified as occupied-dynamic (due to the intersection of observed occupied space and predicted passable space, as explained in Section~\ref{sec:grid_up}).

In this way, it is demonstrated that, even in the absence of semantic input data, the proposed DDOG retains the core capabilities of a standard DOG. 

\begin{figure}[!h]
   \centering
   \includegraphics[width=0.95\columnwidth]{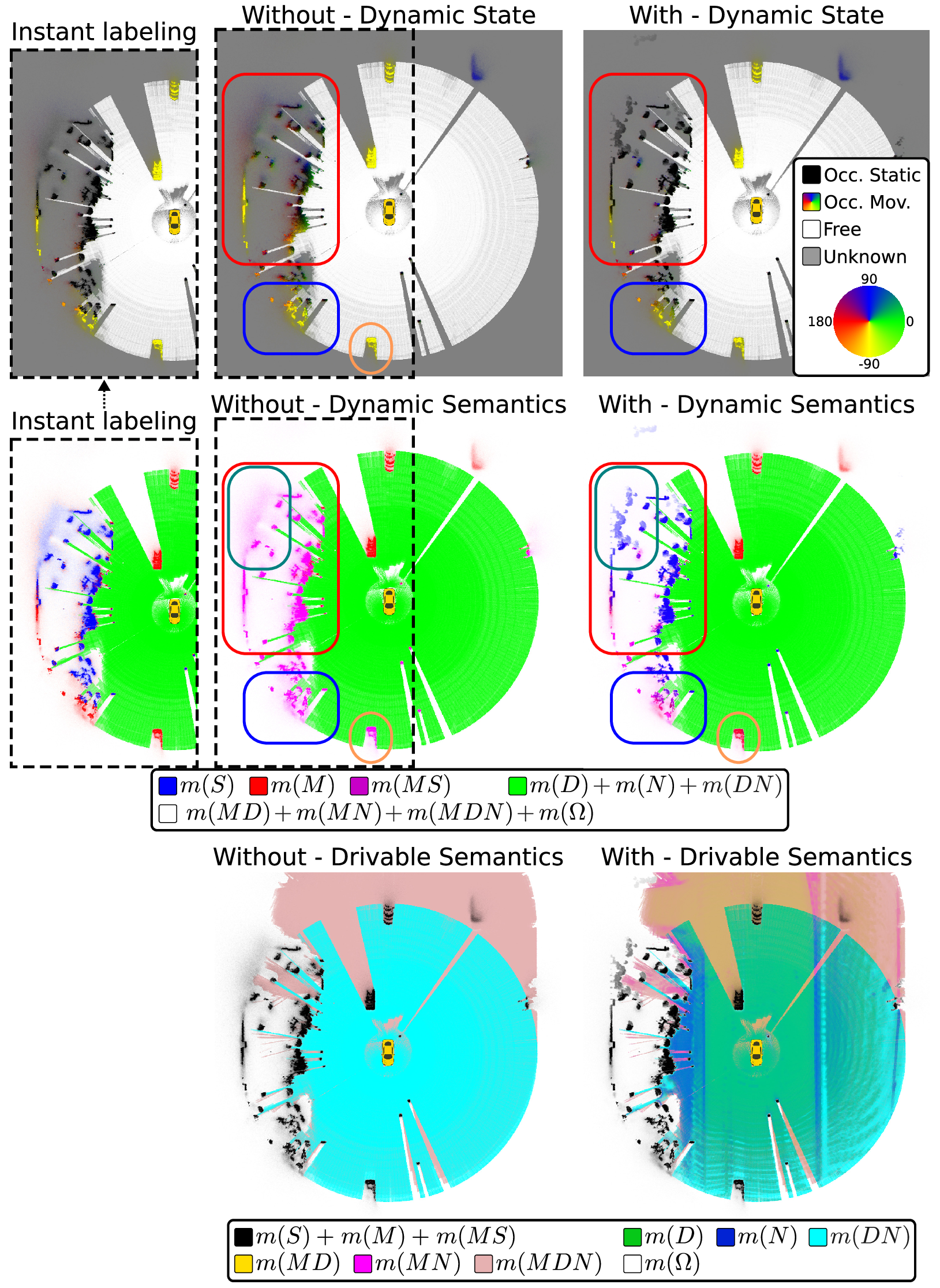}
   \caption{Environment estimation highlighting performance improvements obtained from semantic data inclusion.}
   \label{fig:results_17}
\end{figure}

In comparison, as introduced above, when semantic input is available, the DDOG leverages it to improve the environment estimation. Fig.~\ref{fig:results_17} illustrates another real-world scenario with similar results, further emphasizing these enhancements.

As can be noticed in the vegetation marked with a red rectangle, the dynamic--static classification directly influences the dynamic state convergence of static obstacles.
In the case that a static cell is not estimated as such, its dynamic state is modeled by the particles it contains. However, when relying only on LiDAR data, particles usually do not converge completely to zero velocity; instead, they exhibit random velocities, thus resulting in cells' dynamic states with a near-zero mean value and a high variance \cite{2017_Nuss_Tesis}. Furthermore, in some cases, particles wrongly interpret the sensed occupied space as moving, which leads to the modeling of high velocities \cite{2023_Victor_framework}. Both situations are visible in the marked vegetation for the case without semantic input data. Some cells present dynamic states close to zero, while others have incorrectly estimated higher velocities. In contrast, if semantic input data is available and cells' evidential estimation converges to occupied-static as the most reliable hypothesis, the dynamic state is directly set to zero. This replaces the low estimated velocities of such cells with zero velocity and also reduces the number of ghost velocities.

Similarly, the hypotheses occupied-dynamic and occupied can also be used as a validation tool to further identify false positives. In the proposed DDOG, particles are spread in both occupied-dynamic and occupied cells (with unknown dynamic state). This decision allows the dynamic state estimation to function independently of the classification, as can be seen in the vehicle marked by an orange circle. 
However, particle-based estimation requires some time for convergence, thereby being prone to model wrong velocities in newly detected areas. This situation appears in the vegetation marked by a blue rectangle. For both estimations, with and without semantic input data, cells with incorrect dynamic states appear. Nonetheless, in the case of available semantic input data, the low evidence for the hypothesis occupied-dynamic can be leveraged to recognize this estimation as unreliable (in fact, these cells progressively converge to occupied-static).

In order to obtain similar semantic-based improvements, particle-based DOGs typically perform an instant labeling step by analyzing the cells' estimated dynamic state---in this work, the Mahalanobis distance relative to zero velocity ($D_{mahal}$) is compared against a threshold, determining whether a cell is dynamic or static \cite{2018_Gies, 2018_Nuss}. However, as it is a single-shot interpretation, it is more prone to noise than a temporally filtered classification. Moreover, this instant labeling leads to a binary classification that loses the concept of the uncertain dynamic condition just mentioned.

Lastly, the semantic meaning of the hypotheses is used to guide their temporal evolution by assigning an expected behavior to each individually. For example, the evidence for the occupied-static hypothesis is predicted into the same cell and its confidence is assumed to degrade more slowly over time compared to dynamic objects. This can be observed in the vegetation that is not detected by the LiDAR anymore (marked by a green rectangle). In the case without semantic input data, particles have completely diffused the occupied masses representing these obstacles. Conversely, when semantic input data is available, the occupied-static hypothesis is correctly preserved, with its belief gradually decreasing over time (similarly to static occupancy grids). The same applies to passable space and drivability state. Moreover, both are features that can be assumed to remain unchanged in the near future, thus allowing their preservation with high confidence during longer periods---this will be further demonstrated in the following section experiments.

\subsubsection{Comparison with Baseline}
\label{sec:experiments_comparison_with_baseline}

\begin{figure}[!h]
    \centering    \includegraphics[width=0.95\columnwidth]{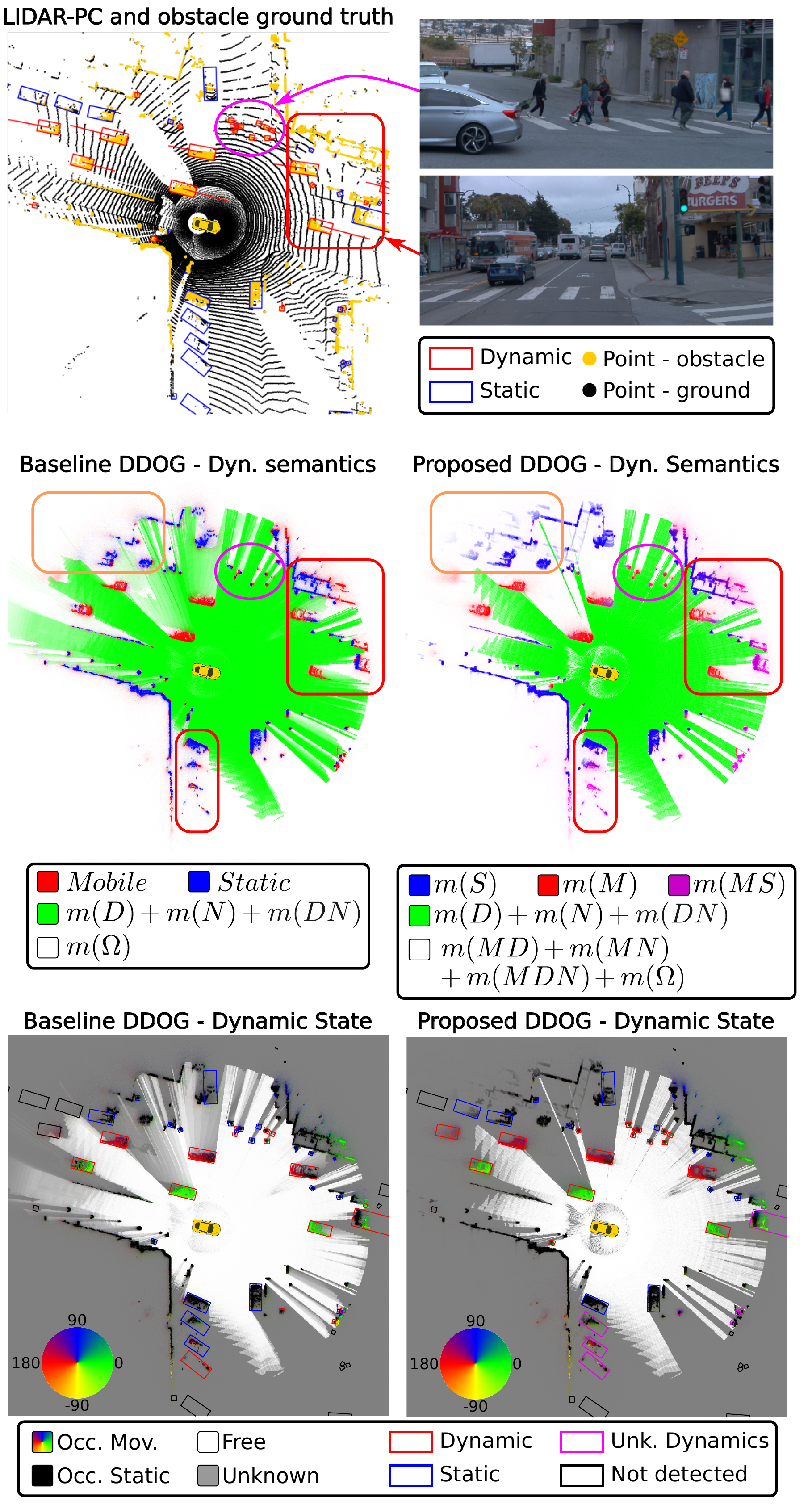}
    \caption{Obstacle-based comparison between baseline and proposed DDOG. For reference, the obstacle ground truth and the point cloud labeled into obstacle--ground are also visualized. }
    \label{fig:80_results}
\end{figure}

The following experiments seek to highlight the improvements obtained compared to the baseline DDOG. First, the enhancements regarding obstacle modeling are addressed, followed by the new capabilities obtained for the navigable space.

Regarding obstacles modeling, Fig.~\ref{fig:80_results} displays a complex scenario with multiple obstacles of different types and dynamic states. The baseline approach does not perform a dynamic--static classification over time; instead, it relies on the previously explained instant labeling. As a result, when comparing it with the proposed DDOG, all the semantic-based enhancements for obstacle modeling explained in the previous experiment can be noticed.
The baseline is generally more susceptible to classification noise. In contrast, the proposed DDOG exhibits greater robustness, presenting fewer false positives and explicitly indicating when the estimation has not yet converged. This is illustrated by the pedestrians marked with a magenta circle, which are slow-moving obstacles, and by the newly detected areas highlighted with red rectangles. In addition to that, the baseline quickly loses the information of currently unperceived static obstacles, whereas the proposed DDOG is capable of preserving it for a longer period---the area denoted by an orange rectangle.

\begin{table}[!h]
\centering
\caption{\mbox{object-level} classification confusion matrices for baseline and proposed DDOGs.}
\label{tab:confusion}
\resizebox{\columnwidth}{!}{%
\begin{tabular}{l|cccc|c}
\cline{2-6}
\textbf{}                                 & \multicolumn{1}{c|}{\textbf{Dynamic}} & \multicolumn{1}{c|}{\textbf{Static}} & \multicolumn{1}{c|}{\textbf{Unk. Dyn.}} & \textbf{Not Detected} & \multicolumn{1}{l|}{\textbf{GT Total}} \\ \cline{2-6} 
\multicolumn{1}{c|}{\textbf{}}            & \multicolumn{4}{c|}{\cellcolor[HTML]{EFEFEF}\textbf{Baseline DDOG}}                                                                            & \multicolumn{1}{l}{\textbf{}}          \\ \hline
\multicolumn{1}{|l|}{\textbf{GT Dynamic}} & \multicolumn{1}{c|}{14}               & \multicolumn{1}{c|}{9}               & \multicolumn{1}{c|}{-}                  & 3                     & \multicolumn{1}{c|}{26}                \\ \hline
\multicolumn{1}{|l|}{\textbf{GT Static}}  & \multicolumn{1}{c|}{3}                & \multicolumn{1}{c|}{13}              & \multicolumn{1}{c|}{-}                  & 19                    & \multicolumn{1}{c|}{35}                \\ \hline
\multicolumn{1}{|l|}{\textbf{Est. Total}} & \multicolumn{1}{c|}{17}               & \multicolumn{1}{c|}{22}              & \multicolumn{1}{c|}{-}                  & 22                    & \multicolumn{1}{c|}{65}                \\ \hline
\multicolumn{1}{c|}{\textbf{}}            & \multicolumn{4}{c|}{\cellcolor[HTML]{EFEFEF}\textbf{Proposed DDOG}}                                                                            & \multicolumn{1}{l}{}                   \\ \hline
\multicolumn{1}{|l|}{\textbf{GT Dynamic}} & \multicolumn{1}{c|}{18}               & \multicolumn{1}{c|}{3}               & \multicolumn{1}{c|}{3}                  & 2                     & \multicolumn{1}{c|}{26}                \\ \hline
\multicolumn{1}{|l|}{\textbf{GT Static}}  & \multicolumn{1}{c|}{0}                & \multicolumn{1}{c|}{11}              & \multicolumn{1}{c|}{6}                  & 18                    & \multicolumn{1}{c|}{35}                \\ \hline
\multicolumn{1}{|l|}{\textbf{Est. Total}} & \multicolumn{1}{c|}{18}               & \multicolumn{1}{c|}{14}              & \multicolumn{1}{c|}{9}                  & 20                    & \multicolumn{1}{c|}{65}                \\ \hline
\end{tabular}%
}
\end{table}

To better illustrate the impact of these differences, an \mbox{object-level} classification confusion matrix is computed. 
Occupied cells within the ground truth obstacles are clustered. Then, the obtained clustered-objects are labeled according to their most frequent cell hypothesis as \textit{Dynamic}, \textit{Static}, \textit{Unknown Dynamics}, and \textit{Not Detected}. This classification is displayed in the third row of Fig.~\ref{fig:80_results} by the color of the bounding boxes. Tab~\ref{tab:confusion} contains the obtained confusion matrices.  
As can be observed, the baseline often misclassifies dynamic and static obstacles, whereas the proposed DDOG provides a more accurate interpretation of the scene and a characterization of its limitations: only three dynamic obstacles are incorrectly labeled as static, and uncertain classifications are explicitly marked as such.

\begin{figure}[!h]
    \centering
    \includegraphics[width=0.95\columnwidth]{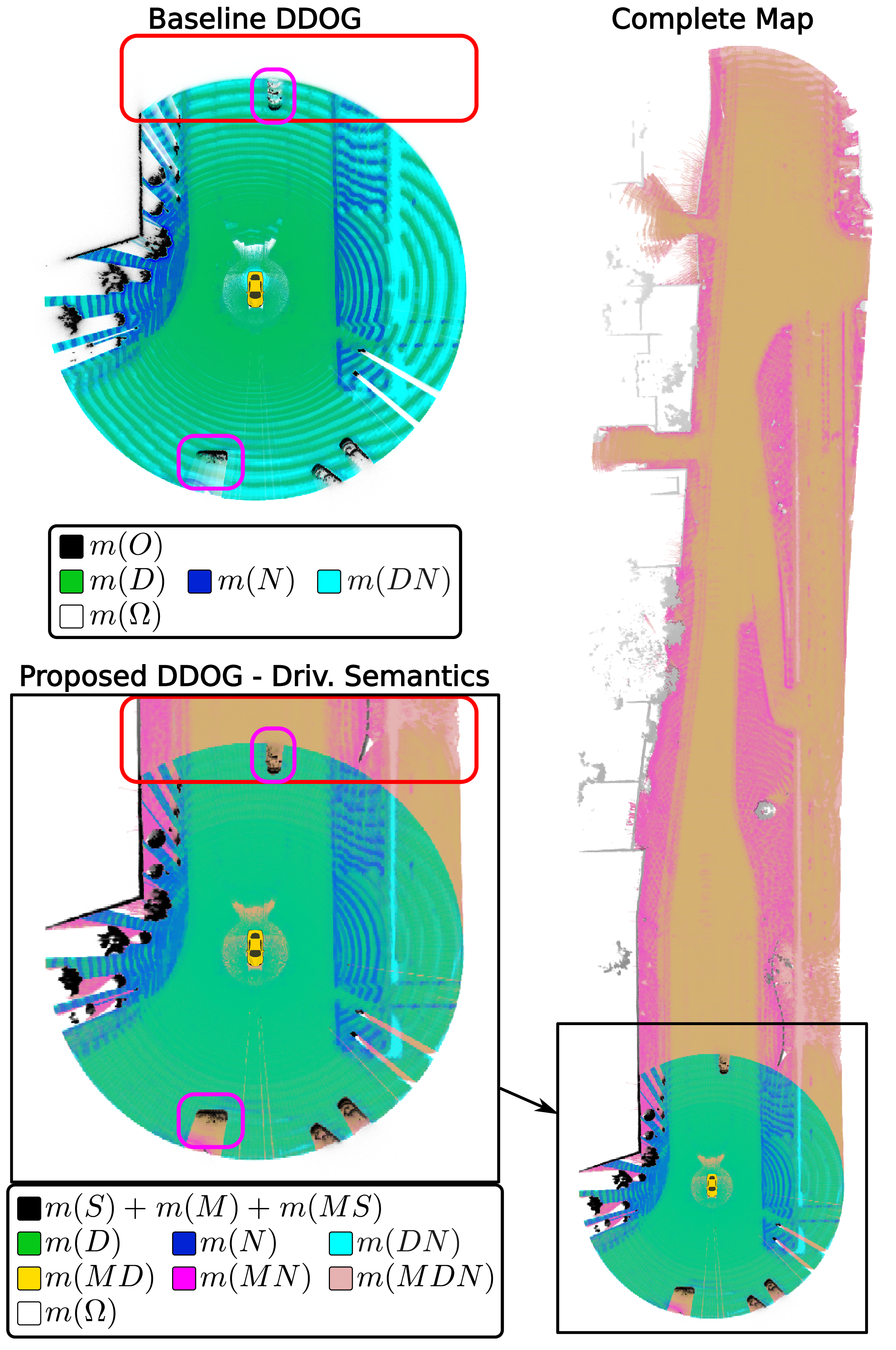}
    \caption{Comparison of the estimated drivable navigable space between baseline and the proposed DDOG. To display the capacity of the proposed DDOG to compute a map of the drivable space, a DDOG with the size of the complete scenario is also shown.}
    \label{fig:montaje_sizemap}
\end{figure}

The last experiment, shown in Fig.~\ref{fig:montaje_sizemap}, compares the modeled navigable space obtained by the proposed DDOG against the baseline. Both methods perform temporal filtering of the free space and the drivable area; thus, the main difference lies in the derivation of the passable space and its use to preserve the drivability data.
The baseline predicts the free space as in a static grid, i.e., it is maintained over time, progressively reducing its confidence to model temporal uncertainty. The proposed DDOG does not predict the absence of obstacles; instead, it considers the previously measured free space as a passable area. The utility of this different representation can be appreciated in the vehicles moving into a space previously perceived as free, which are marked by a purple rectangle. In the baseline, the occluded part of the vehicles is wrongly modeled as free, since free space is maintained between iterations. In contrast, in the proposed approach, these areas are considered as passable---either free or occupied by a dynamic obstacle, being the latter the correct hypothesis. 
Moreover, the baseline loses drivability information due to its complete dependency on the free space evidence. The proposed DDOG addresses this issue by inheriting the drivability state from previously passable space and treating both as reliable over time. This distinction is clearly notable in the area highlighted by the red rectangle. Since the ego-vehicle is currently stationary, the baseline has lost all past information. In contrast, the proposed DDOG retains it as passable-drivable and passable-non-drivable. In fact, as shown on the right side of the figure, this enables the construction and maintenance of a map of the complete drivable area.

\subsubsection{Complex Scenarios}

The latest qualitative experiments are designed to demonstrate the robustness and consistency of the proposed DDOG by evaluating its performance across different scenarios characterized by distinct challenges, including sparse data, occlusions and the appearance and disappearance of objects.

\begin{figure}[!h]
    \centering
    \includegraphics[width=\columnwidth]{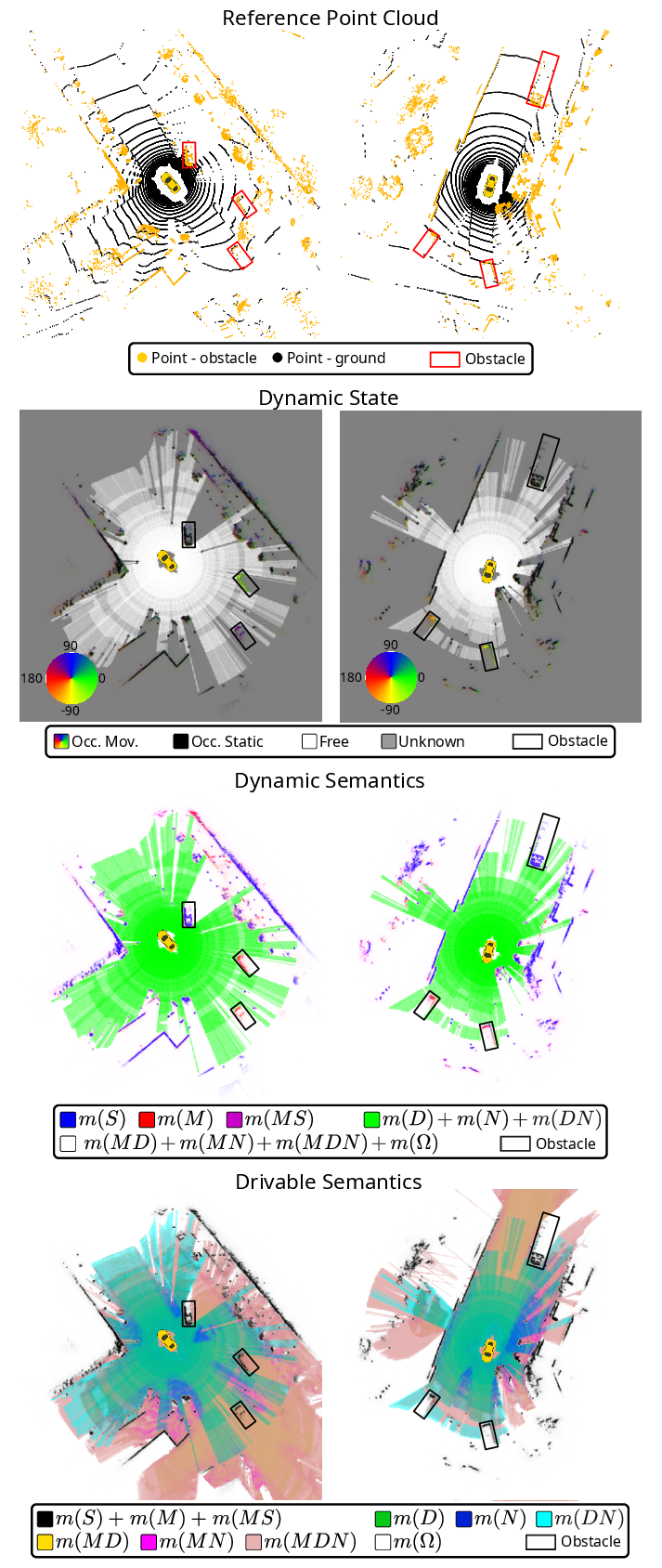}
    \caption{Performance of the proposed DDOG in two different scenarios from nuScenes dataset.}
    \label{fig:nuscenes}
\end{figure}

Figure~\ref{fig:nuscenes} illustrates the performance of the DDOG under sparser sensing conditions. For this purpose, the public nuScenes dataset \cite{nuscenes} is used, considering only its single 32-layer LiDAR sensor as input. Two different urban scenarios are selected, in which the ego-vehicle travels along roads containing elements such as intersections and traffic islands, as well as dynamic and static obstacles.

The lower sensing capabilities are clearly visible in the reference point clouds, and their impact is reflected in the estimated obstacle shapes, which are less dense, and in the reduced range of the inferred free space, whether drivable or non-drivable. Despite this reduced amount of available information, the proposed DDOG still achieves good results. 
Regarding the obstacles, moving vehicles are correctly modeled as dynamic by the semantic classification, while the rest of the elements show a general convergence toward the occupied-static hypothesis. This behavior is further supported by the dynamic state estimation: cells associated with moving vehicles exhibit dynamic velocities with accurate orientations, whereas the remaining obstacles are represented by cells tending toward zero velocity. 
With respect to the navigable space, the distinction between currently detected free space and passable space is properly maintained. Moreover, although there is more space with unknown drivability, in the areas where enough data is accumulated, an adequate distinction between road and off-road areas is achieved in areas where enough data is accumulated.

\begin{figure}[!h]
    \centering
    \includegraphics[width=\columnwidth]{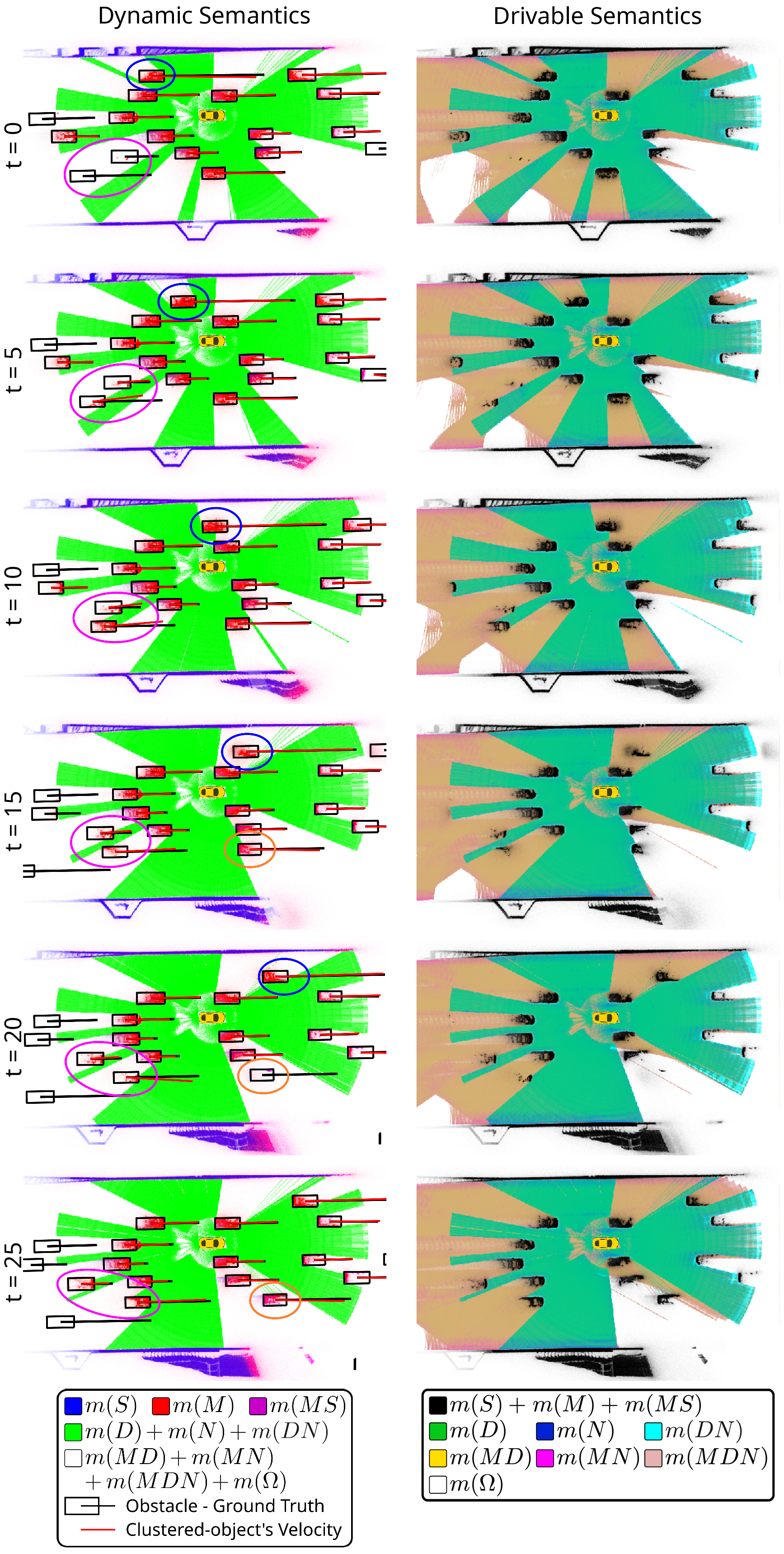}
    \caption{Temporal evolution of DDOG's environment estimation. The estimated dynamic state is visualized through the velocity vectors of the clustered-objects. For reference, the obstacles' ground truth is also visualized. }
    \label{fig:evolucion}
\end{figure}

The last qualitative experiment, Fig.~\ref{fig:evolucion}, displays the temporal evolution of the DDOG in a crowded multi-lane road scene from Waymo Open Dataset. This scenario is considered particularly relevant due to the large number of vehicles driving around the ego-vehicle, which generates frequent occlusions that cause surrounding vehicles to be intermittently hidden from view.

Despite these conditions, the DDOG is able to obtain good overall results: the road is correctly detected as drivable space, while the vehicles are modeled as dynamic occupied space with accurate dynamic states (these are visualized through the red velocity vectors, which are computed by clustering the cells, as done in see Section~\ref{sec:experiment_2}, and averaging the dynamic state). 
Regarding the impact of occlusions on the estimation, as expected, differences can be observed depending on their severity and duration. For vehicles such as the one highlighted by the blue circle (t = 5 to t = 20), some LiDAR beams can bypass the occluding vehicle, allowing continuous detection with only a minor reduction in the detected footprint while maintaining an accurate and consistent dynamic state. 
Vehicles highlighted with magenta circles (t = 0 to t = 25) experience intermittent partial or complete occlusions, which can significantly reduce the detected footprint and, in some cases, temporarily lead to the disappearance of the vehicle. Nevertheless, the proposed approach is able to properly handle these challenging situations, with a limited degradation in the estimated velocity, followed by a fast convergence once sufficient data becomes available. 
Finally, some vehicles may temporarily disappear and reappear due to complete occlusions, as shown by the vehicle in the orange rectangle (t = 15 to t = 25), but they are rapidly re-detected and recover their estimation.

\subsection{Quantitative Evaluation}

The quantitative evaluation conducted analyzes the grid's ability to (i)~classify occupied space into \textit{dynamic} or \textit{static}, (ii)~classify navigable space (free and passable) into \textit{drivable} or \textit{non-drivable}, and (iii)~estimate the dynamic state of obstacles. 

This section first presents the selected metrics, followed by the intermediate steps used to compute them, and finally, the quantitative results on the complete evaluation dataset are provided.

\subsubsection{Evaluation Metrics}

For the semantic evaluation, the metrics Precision, Recall, and F1-score are used. They are computed separately for dynamic--static obstacles and drivable--non-drivable space, by comparing a labeled version of the estimated DDOG with the corresponding ground truth data. For the dynamic state estimation evaluation, the velocity mean absolute error is calculated at cell- and object-level.

As introduced in Section~\ref{sec:dataset}, obstacle ground truth annotations include only vehicles, cyclists, pedestrians, and traffic signs. Consequently, obstacle-related metrics are calculated considering only the cells located within the bounding boxes of these annotated objects. Also, as road users may occupy the road surface, their corresponding cells are excluded from the drivability evaluation.

\subsubsection{Semantic Labeled Grid}

\begin{figure}[!h]
    \centering
    \includegraphics[width=0.95\columnwidth]{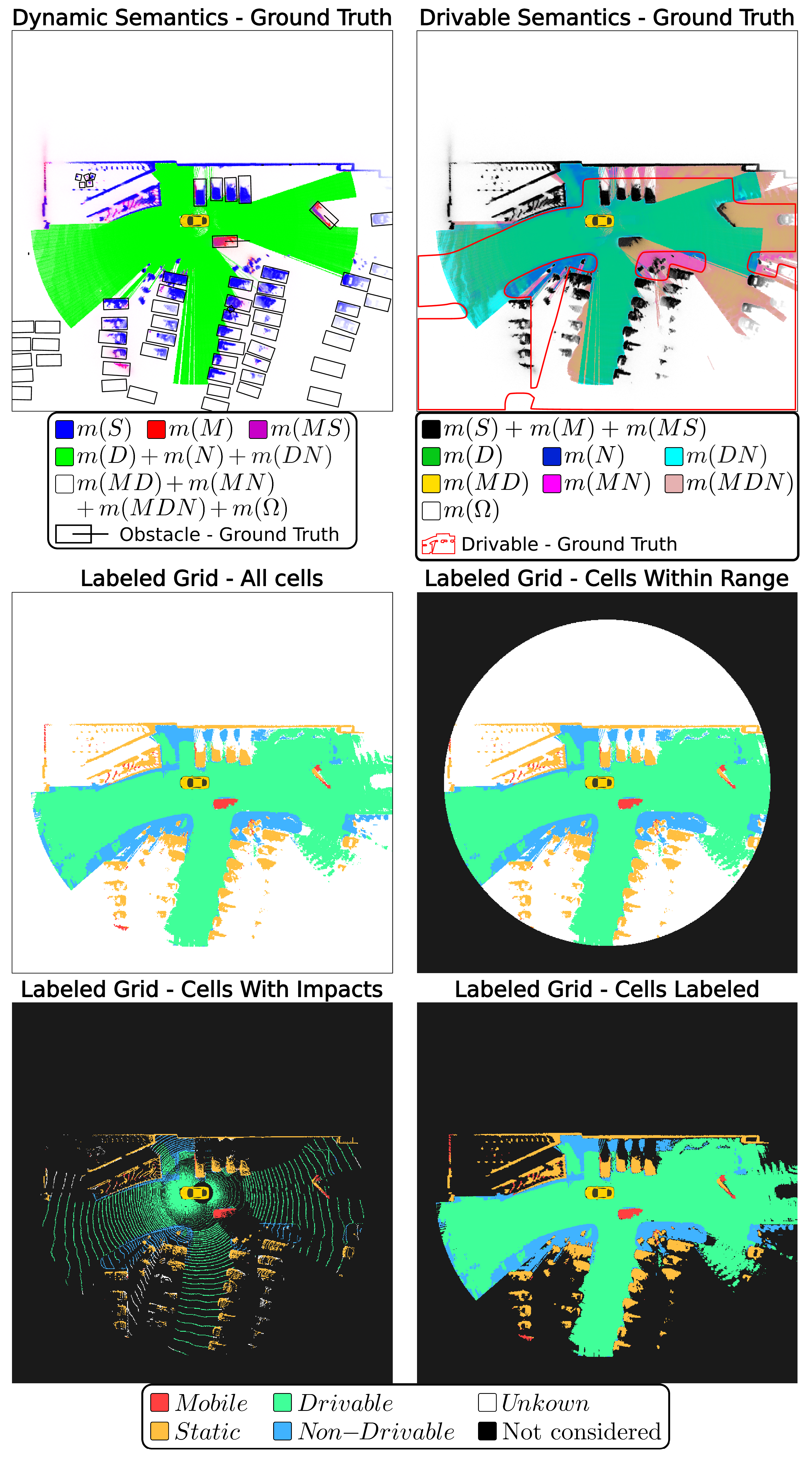}
    \caption{Labeled grid and subsets for semantic evaluation.}
    \label{fig:27_montaje}
\end{figure}

To perform the semantic evaluation, the estimated evidential grid is first labeled according to the ground truth data into: 
\mbox{$\ell = \{\textit{\text{Mobile, Static, Drivable, Non-Drivable, Unknown}}\}$}. 
This labeled grid $\mathcal{G}_\ell$ is calculated following the next semantic mapping for each cell:
\begin{equation}
\resizebox{0.9\columnwidth}{!}{$
    \label{eq:labeled_grid}
    \begin{array}{l}
         \vartheta_\ell^c(\textit{\text{Mobile}}) = m^c(M) + m^c(MS) \\
         \vartheta_\ell^c(\textit{\text{Static}}) = m^c(S) + m^c(MS) \\
         \vartheta_\ell^c(\textit{\text{Drivable}}) = m^c(D) + m^c(MD)  + m^c(DN)\\
         \vartheta_\ell^c(\textit{\text{Non-Drivable}}) = m^c(N) + m^c(MN) + m^c(DN) \\
         \vartheta_\ell^c(\textit{\text{Unknown}}) = m^c(MDN) + m^c(MSDN) \\
    \end{array}
    $}
\end{equation}
\noindent The cell is assigned the label with the highest value $\vartheta(\cdot)$. In case of a tie, the most conservative label is selected: \textit{Static} over \textit{Mobile}, and \textit{Non-Drivable} over \textit{Drivable}. An example of a $\mathcal{G}_\ell$ is shown in Fig.~\ref{fig:27_montaje}

To account for the bias introduced by unobserved cells or cells with limited information, the semantic metrics are calculated using four different sets of cells: (i)~all cells, (ii)~cells within the observation range, (iii)~cells within the range with LiDAR impacts, and (iv)~cells with labeled semantics---see Fig.~\ref{fig:27_montaje}. Each subset addresses a specific condition: the general case, the cells that should ideally be visible, the cells directly perceived by the sensor, and the resulting modeled space. 

The classification of the baseline DDOG is calculated analogously for the drivable area, whereas for the occupied space, the instant labeling introduced in Section~\ref{sec:experiment_2} is used. 
The ground truth labeled grid is obtained by labeling obstacles as \textit{Mobile} if their velocity exceeds a predefined threshold (2 km/h for vehicles and cyclists, and 0.5 km/h for pedestrians) and \textit{Static} otherwise. For drivable space estimation, the ground truth road map is used: a cell is considered \textit{Drivable} if it lies within the defined road boundaries and \textit{Non-Drivable} if not.

\subsubsection{Dynamic State and Object-level Representation}

As explained in Section~\ref{sec:representation} and showcased in Section~\ref{sec:experiment_2}, cells' dynamic state can be modeled differently depending on the occupied space hypothesis. For quantitative evaluation, the dynamic state is selected according to the classification presented in (\ref{eq:labeled_grid}). If a cell is considered \textit{Mobile}, the dynamic state is determined from the particles according to (\ref{eq:part_dynamic_state}). Otherwise, the cell is labeled as \textit{Static}, the dynamic state is considered as zero.

In addition to cell-level evaluation, an \mbox{object-level} evaluation is included to provide the results aggregated by object (which is a common subsequent step \cite{2023_Victor_framework, 2023_victor_comparison, 2017_steyer_tracking}) and to ensure a fair comparison between the baseline and the proposed DDOG by selecting only the obstacles modeled by both.
As done in the second experiment of Section~\ref{sec:experiment_2} (Fig~\ref{fig:results_17}), clustered-objects are obtained by clustering the cells within the ground truth bounding boxes. Then, they are labeled as \textit{Mobile} or \textit{Static} alike (\ref{eq:labeled_grid}) and their dynamic state is calculated as just explained above, but considering all the associated cells.
In this case, since the process involves the aggregation of multiple cells, a noise filtering step is applied: very low occupied-dynamic and occupied-static evidences are treated as zero.

\begin{figure}[!h]
    \centering
    \includegraphics[width=0.95\columnwidth]{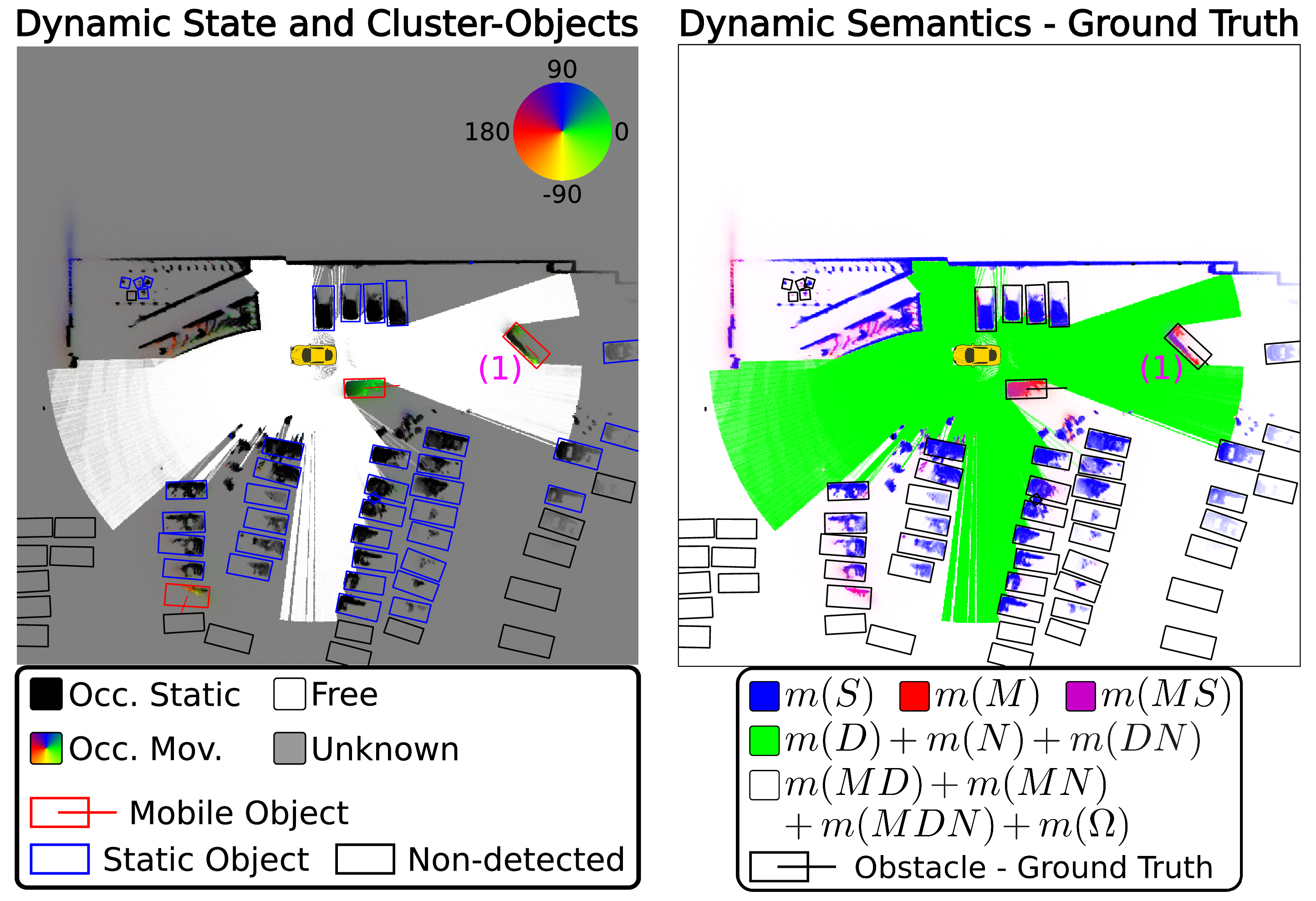}
    \caption{Estimated dynamic state and clustered-objects.}
    \label{fig:27_montaje_objects}
\end{figure}

Fig.~\ref{fig:27_montaje_objects} provides an example of these clustered-objects. Aggregating the cells into a common object can yield a joint state that is potentially closer to the real one. This is clearly visible in the vehicle that has just started moving (1), whose \mbox{object-level} label is \textit{Mobile} and its velocity vector is lower but still approximately correct, whereas several of its cells exhibit near-zero velocities and are classified as \textit{Static}.

For the baseline, the same calculations are performed. For the ground truth dynamic states, the velocity vector of the annotated obstacles is used.

\subsubsection{Complete Evaluation Dataset Quantitative Results}

The quantitative results of both the baseline and proposed DDOGs are provided in Tab.~\ref{tab:metrics_dyn_stat}, \ref{tab:metrics_driv} for the estimated semantics, and in Tab.~\ref{tab:metrics_vel} for the estimated dynamic state.  
Additionally, as a state-of-the-art reference for LiDAR-based DOG approaches with Dynamic–Static semantic estimation, the results obtained with an implementation of the method proposed in~\cite{2018_Steyer_grid} are also included, hereafter referred to as Dyn--Static DOG.

For the semantic evaluation (Tab.~\ref{tab:metrics_dyn_stat} and \ref{tab:metrics_driv}), a clear increase in the Recall can be noticed across the subsets. This is because each subset focuses on estimated cells to a different extent, i.e., reducing the false negatives caused by unknown cells. In contrast, the Precision tends to be more stable, with slightly greater reliability in those subsets focusing on the currently observed area.

Regarding the dynamic--static classification (Tab.~\ref{tab:metrics_dyn_stat}), a general improvement over the baseline can be seen. This is mainly attributed to the integration of the classification into the filtering process itself. As previously discussed during the qualitative evaluation in Section~\ref{sec:experiments_comparison_with_baseline}, the temporal filtering of this classification allows the proposed DDOG to yield more robust results compared to the instant classification used in the baseline. 
Similarly, the Dyn--Static DOG, which also incorporates temporal filtering, achieves better classification performance than the baseline. Still, the proposed approach is able to attain higher precision, thus leading to superior overall results.

\begin{table}[!h]
\centering
\caption{Dynamic--static semantic metrics for the complete evaluation dataset.}
\label{tab:metrics_dyn_stat}
\begin{tabular}{lccc|}
\cline{2-4}
\multicolumn{1}{l|}{}                                   & \multicolumn{1}{c|}{\textbf{Precision}} & \multicolumn{1}{c|}{\textbf{Recall}} & \textbf{F1-score} \\ \hline
\multicolumn{4}{|c|}{\cellcolor[HTML]{EFEFEF}\textbf{Baseline}}                                                                                              \\ \hline
\multicolumn{1}{|l|}{\textbf{All Cells}}                & \multicolumn{1}{c|}{0.70}               & \multicolumn{1}{c|}{0.22}            & 0.33              \\ \hline
\multicolumn{1}{|l|}{\textbf{Cells within range}}       & \multicolumn{1}{c|}{0.71}               & \multicolumn{1}{c|}{0.29}            & 0.42              \\ \hline
\multicolumn{1}{|l|}{\textbf{Cells with valid impacts}} & \multicolumn{1}{c|}{0.73}               & \multicolumn{1}{c|}{0.59}            & 0.66              \\ \hline
\multicolumn{1}{|l|}{\textbf{Labeled Cells}}            & \multicolumn{1}{c|}{0.70}               & \multicolumn{1}{c|}{0.75}            & 0.73              \\ \hline
\multicolumn{4}{|c|}{\cellcolor[HTML]{EFEFEF}\textbf{Dyn--Static DOG}}                                                                                        \\ \hline
\multicolumn{1}{|l|}{\textbf{All Cells}}                & \multicolumn{1}{c|}{0.83}               & \multicolumn{1}{c|}{0.27}            & {0.41}     \\ \hline
\multicolumn{1}{|l|}{\textbf{Cells within range}}       & \multicolumn{1}{c|}{0.84}               & \multicolumn{1}{c|}{0.36}            & {0.50}     \\ \hline
\multicolumn{1}{|l|}{\textbf{Cells with valid impacts}} & \multicolumn{1}{c|}{0.87}               & \multicolumn{1}{c|}{0.69}            & {0.77}     \\ \hline
\multicolumn{1}{|l|}{\textbf{Labeled Cells}}            & \multicolumn{1}{c|}{0.82}               & \multicolumn{1}{c|}{0.82}            & {0.82}     \\ \hline
\multicolumn{4}{|c|}{\cellcolor[HTML]{EFEFEF}\textbf{Proposed}}                                                                                              \\ \hline
\multicolumn{1}{|l|}{\textbf{All Cells}}                & \multicolumn{1}{c|}{0.92}               & \multicolumn{1}{c|}{0.29}            & \textbf{0.44}     \\ \hline
\multicolumn{1}{|l|}{\textbf{Cells within range}}       & \multicolumn{1}{c|}{0.94}               & \multicolumn{1}{c|}{0.38}            & \textbf{0.55}     \\ \hline
\multicolumn{1}{|l|}{\textbf{Cells with valid impacts}} & \multicolumn{1}{c|}{0.95}               & \multicolumn{1}{c|}{0.67}            & \textbf{0.79}     \\ \hline
\multicolumn{1}{|l|}{\textbf{Labeled Cells}}            & \multicolumn{1}{c|}{0.92}               & \multicolumn{1}{c|}{0.80}            & \textbf{0.86}     \\ \hline
\end{tabular}
\end{table}

\begin{table}[!h]
\centering
\caption{Drivable--Non-drivable semantic metrics for the complete evaluation dataset.}
\label{tab:metrics_driv}
\begin{tabular}{lccc|}
\cline{2-4}
\multicolumn{1}{l|}{}                                   & \multicolumn{1}{c|}{\textbf{Precision}} & \multicolumn{1}{c|}{\textbf{Recall}} & \textbf{F1-score} \\ \hline
\multicolumn{4}{|c|}{\cellcolor[HTML]{EFEFEF}\textbf{Baseline}}                                                                                              \\ \hline
\multicolumn{1}{|l|}{\textbf{All Cells}}                & \multicolumn{1}{c|}{0.88}               & \multicolumn{1}{c|}{0.41}            & 0.56              \\ \hline
\multicolumn{1}{|l|}{\textbf{Cells within range}}       & \multicolumn{1}{c|}{0.87}               & \multicolumn{1}{c|}{0.58}            & 0.70              \\ \hline
\multicolumn{1}{|l|}{\textbf{Cells with valid impacts}} & \multicolumn{1}{c|}{0.88}               & \multicolumn{1}{c|}{0.85}            & 0.86              \\ \hline
\multicolumn{1}{|l|}{\textbf{Labeled Cells}}            & \multicolumn{1}{c|}{0.88}               & \multicolumn{1}{c|}{0.96}            & \textbf{0.92}     \\ \hline
\multicolumn{4}{|c|}{\cellcolor[HTML]{EFEFEF}\textbf{Proposed}}                                                                                              \\ \hline
\multicolumn{1}{|l|}{\textbf{All Cells}}                & \multicolumn{1}{c|}{0.85}               & \multicolumn{1}{c|}{0.57}            & \textbf{0.68}     \\ \hline
\multicolumn{1}{|l|}{\textbf{Cells within range}}       & \multicolumn{1}{c|}{0.86}               & \multicolumn{1}{c|}{0.73}            & \textbf{0.79}     \\ \hline
\multicolumn{1}{|l|}{\textbf{Cells with valid impacts}} & \multicolumn{1}{c|}{0.87}               & \multicolumn{1}{c|}{0.88}            & \textbf{0.88}     \\ \hline
\multicolumn{1}{|l|}{\textbf{Labeled Cells}}            & \multicolumn{1}{c|}{0.85}               & \multicolumn{1}{c|}{0.96}            & 0.90              \\ \hline
\end{tabular}
\end{table}

Focusing on the drivability classification (Tab.~\ref{tab:metrics_driv}), the proposed approach demonstrates improvements in the subsets most affected by unknown cells: the subsets including all cells and those within the observation range. This difference arises because the baseline loses the drivability information over time, whereas the proposed DDOG preserves it as a passable area. For the subsets that focus on cells likely to contain valid semantic information, the performance is nearly the same, as both methods perform temporal filtering.

\begin{table}[!h]
\centering
\caption{Dynamic state metrics for the complete evaluation dataset. Error in the velocity is provided in m/s.}
\label{tab:metrics_vel}
\begin{tabular}{llcc|}
\cline{2-4}
\multicolumn{1}{c|}{}                                         & \multicolumn{1}{l|}{\textbf{Object Type}}  & \multicolumn{1}{c|}{\textbf{MAE $v_x$}} & \textbf{MAE $v_y$} \\ \hline
\multicolumn{4}{|c|}{\cellcolor[HTML]{EFEFEF}\textbf{Baseline}}                                                                                                           \\ \hline
\multicolumn{1}{|l|}{\textbf{Cell-level}}                     & \multicolumn{1}{l|}{\textbf{All}}          & \multicolumn{1}{c|}{0.486}              & 0.465              \\ \hline
\multicolumn{1}{|l|}{}                                        & \multicolumn{1}{l|}{\textbf{All}}          & \multicolumn{1}{c|}{0.307}              & 0.293              \\ \cline{2-4} 
\multicolumn{1}{|l|}{}                                        & \multicolumn{1}{l|}{\textbf{Vehicle}}      & \multicolumn{1}{c|}{0.287}              & {0.268}              \\ \cline{2-4} 
\multicolumn{1}{|l|}{}                                        & \multicolumn{1}{l|}{\textbf{Cyclist}}      & \multicolumn{1}{c|}{0.329}              & 0.350              \\ \cline{2-4} 
\multicolumn{1}{|l|}{}                                        & \multicolumn{1}{l|}{\textbf{Pedestrian}}   & \multicolumn{1}{c|}{0.402}              & 0.396              \\ \cline{2-4} 
\multicolumn{1}{|l|}{\multirow{-5}{*}{\textbf{Object-level}}} & \multicolumn{1}{l|}{\textbf{Traffic sign}} & \multicolumn{1}{c|}{0.104}              & 0.090              \\ \hline
\multicolumn{4}{|c|}{\cellcolor[HTML]{EFEFEF}\textbf{Dyn--Static DOG}}                                                                                                           \\ \hline
\multicolumn{1}{|l|}{\textbf{Cell-level}}                     & \multicolumn{1}{l|}{\textbf{All}}          & \multicolumn{1}{c|}{{\textbf{0.397}}}              & {0.393}              \\ \hline
\multicolumn{1}{|l|}{}                                        & \multicolumn{1}{l|}{\textbf{All}}          & \multicolumn{1}{c|}{{0.267}}              & {0.258}              \\ \cline{2-4} 
\multicolumn{1}{|l|}{}                                        & \multicolumn{1}{l|}{\textbf{Vehicle}}      & \multicolumn{1}{c|}{{0.256}}              & {0.244}              \\ \cline{2-4} 
\multicolumn{1}{|l|}{}                                        & \multicolumn{1}{l|}{\textbf{Cyclist}}      & \multicolumn{1}{c|}{{0.376}}              & {0.347}              \\ \cline{2-4} 
\multicolumn{1}{|l|}{}                                        & \multicolumn{1}{l|}{\textbf{Pedestrian}}   & \multicolumn{1}{c|}{{0.347}}              & {0.346}              \\ \cline{2-4} 
\multicolumn{1}{|l|}{\multirow{-5}{*}{\textbf{Object-level}}} & \multicolumn{1}{l|}{\textbf{Traffic sign}} & \multicolumn{1}{c|}{\textbf{0.041}}              & \textbf{0.035}              \\ \hline
\multicolumn{4}{|c|}{\cellcolor[HTML]{EFEFEF}\textbf{Proposed}}                                                                                                           \\ \hline
\multicolumn{1}{|l|}{\textbf{Cell-level}}                     & \multicolumn{1}{l|}{\textbf{All}}          & \multicolumn{1}{c|}{\textbf{0.397}}              & \textbf{0.370}              \\ \hline
\multicolumn{1}{|l|}{}                                        & \multicolumn{1}{l|}{\textbf{All}}          & \multicolumn{1}{c|}{\textbf{0.248}}              & \textbf{0.238}              \\ \cline{2-4} 
\multicolumn{1}{|l|}{}                                        & \multicolumn{1}{l|}{\textbf{Vehicle}}      & \multicolumn{1}{c|}{\textbf{0.253}}              & \textbf{0.237}              \\ \cline{2-4} 
\multicolumn{1}{|l|}{}                                        & \multicolumn{1}{l|}{\textbf{Cyclist}}      & \multicolumn{1}{c|}{\textbf{0.284}}              & \textbf{0.273}              \\ \cline{2-4} 
\multicolumn{1}{|l|}{}                                        & \multicolumn{1}{l|}{\textbf{Pedestrian}}   & \multicolumn{1}{c|}{\textbf{0.289}}              & \textbf{0.291}              \\ \cline{2-4} 
\multicolumn{1}{|l|}{\multirow{-5}{*}{\textbf{Object-level}}} & \multicolumn{1}{l|}{\textbf{Traffic sign}} & \multicolumn{1}{c|}{{0.055}}              & {0.054}              \\ \hline
\end{tabular}
\end{table}

Lastly, for the dynamic state estimation (Tab.~\ref{tab:metrics_vel}), the proposed approach also yields the lowest estimation error at both cell- and object-level. This is primarily attributed to the improved differentiation between dynamic and static obstacles. 
Indeed, as can be observed in the \mbox{object-level} evaluation divided by object type, the most notable improvement occurs with pedestrians, who can be either dynamic or static and, when moving, tend to exhibit velocities closer to zero compared to other object classes.

\section{Conclusions and Future Work}
\label{sec:conclusions}

This paper has presented a novel DDOG capable of jointly estimating occupancy, obstacles' dynamics, and semantics for obstacles and drivability.

To achieve this, the proposed approach combines an evidential grid that models the occupancy and semantic data together, with a particle filter that estimates the dynamic state of obstacles. Unifying the estimation of these features within a single framework not only yields a comprehensive and compact environment description but also enables the harnessing of synergies between them, allowing the estimation process to be guided for improved overall results. 
Moreover, the framework is also designed to be robust in the case of semantic input data absence, reverting in that case to a behavior comparable to a standard DOG. 

Results obtained with real sensor data in urban scenarios demonstrate that the proposed approach can successfully obtain the desired environment description---even under LiDAR-only configurations without recourse to learning methods. Moreover, improvements are evidenced by the comparison with previous work, where the proposed method achieves a more robust obstacle classification, more temporally consistent drivable space modeling, and lower error in the dynamic state estimation. 

Future work will focus on extending the DDOG's capabilities by incorporating additional semantic classes and leveraging the corresponding emerging synergies. Also, a real-time implementation will be developed by exploiting GPU acceleration and parallel computing capabilities.

\bibliographystyle{IEEEtran}
\bibliography{reference.bib}

\vspace{-3pt}

\begin{IEEEbiography}[{\includegraphics[width=1in,height=1.25in,clip,keepaspectratio]{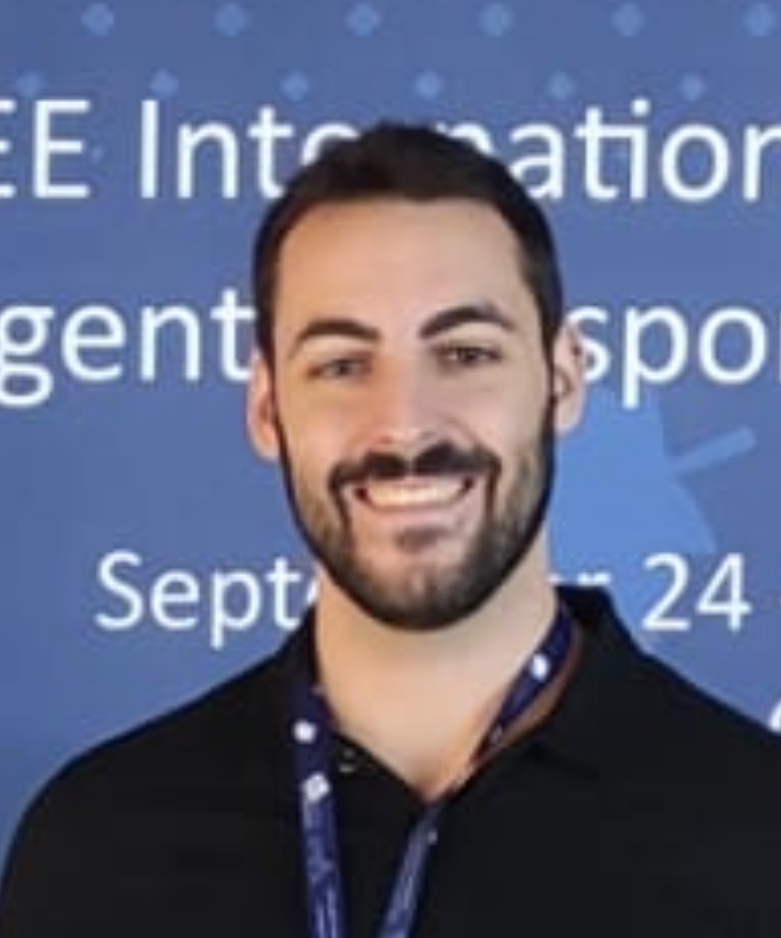}}]{V\'{i}ctor Jim\'{e}nez-Bermejo}~obtained his master's degree in Automation and Robotics in 2019 and his PhD in Automation and Robotics in 2024, both from the Universidad Polit\'{e}cnica de Madrid. His PhD thesis received the ``Cum Laude'' distinction. He is currently a Post-Doctoral Researcher at the Centre for Automation and Robotics (CSIC-UPM) within the AUTOPIA research group in Madrid, Spain. He has been involved in both national and European research projects on autonomous vehicles. His research interests include autonomous driving, perception, and localization.
\end{IEEEbiography}

\begin{IEEEbiography}[{\includegraphics[width=1in,height=1.25in,clip,keepaspectratio]{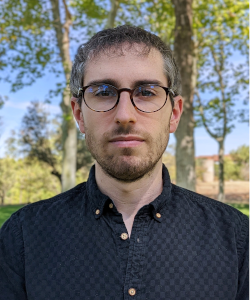}}]{Juan Luis Hortelano}~graduated as a Telecommunications Engineer at Universidad Politécnica de Madrid in 2015. In 2017 he received his master's Degree in Advanced Robotic Systems from the University of Southern Denmark with a specialization in mobile robotics. From 2015 to 2020 he lived and worked in Denmark where he was technical lead in mobile robotics at Blue Ocean Robotics and developed an antibodies testing robot for the Danish government while working at Novo Nordisk. Currently, he is a CUDA Researcher and a PhD candidate with research activities related to perception, computer vision and drivable area estimation.
\end{IEEEbiography}

\begin{IEEEbiography}[{\includegraphics[width=1in,height=1.25in,clip,keepaspectratio]{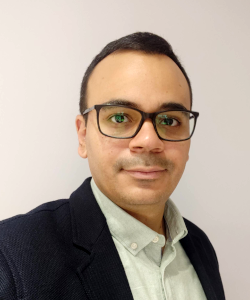}}]{Jorge Godoy}~received the degree in Electronics Engineering from Universidad Sim\'{o}n Bol\'{i}var in 2008, and the M.E. and Ph.D. degrees in Automation and Robotics from Universidad Polit\'{e}cnica de Madridin 2011 and 2013, respectively. His research mainly focused on connected and automated vehicles at the AUTOPIA research group of the Centre for Automation and Robotics (CSIC-UPM) until 2017, when he joined the Intelligent Control research group at Universidad Polit\'{e}cnica de Madrid under the Juan de la Cierva program as a Postdoctoral Researcher.
He currently serves as a Tenured Scientist at the Centre for Automation and Robotics (CSIC-UPM), where he returned in 2022. He has participated in more than 15 projects in the field of connected and automated vehicles and has published over 60 articles in international journals and conferences. His research interests include perception, decision-making, path planning, and interaction of connected and automated vehicles.
\end{IEEEbiography}

\begin{IEEEbiography}[{\includegraphics[width=1in,height=1.25in,clip,keepaspectratio]{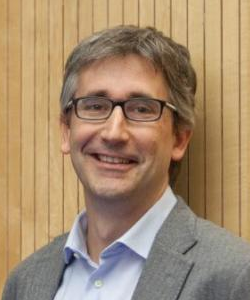}}]{Jorge Villagrá}~holds a degree in Industrial Engineering from the Polytechnic University of Madrid and a PhD in Real-Time Computing, Robotics and Automatic Control from the École des Mines de Paris (France) since 2006. He leads the AUTOPIA research group at CSIC since October 2016. He has participated in more than 40 R\&D projects of which he is or has been principal investigator in half of them. He is a regular speaker in various specialized forums and has published more than 100 articles in international journals and conferences on decision-making, world modeling, prediction, planning and control of connected and automated vehicles.
\end{IEEEbiography}

\vfill

\end{document}